\documentclass[11pt,a4paper]{article}
\usepackage[T1]{fontenc}
\usepackage[utf8]{inputenc}
\usepackage{lmodern}
\usepackage{textcomp}
\usepackage[a4paper,margin=2.5cm]{geometry}
\usepackage{graphicx}
\usepackage{array}
\usepackage{ragged2e}
\usepackage{booktabs}
\usepackage{caption}
\usepackage{enumitem}
\setlist{itemsep=2pt,topsep=4pt}
\usepackage{microtype}
\usepackage{xcolor}
\usepackage[hidelinks,pdftitle={A Multi-Agent Artificial Intelligence Platform for Integrating State-of-the-Art AI Forecasting Models in the Atmospheric Sciences},pdfauthor={Bayley Knights, Erick Giovani Sperandio Nascimento}]{hyperref}
\usepackage{xurl}
\usepackage{float}

\title{A Multi-Agent Artificial Intelligence Platform for Integrating State-of-the-Art AI Forecasting Models in the Atmospheric Sciences}
\date{}

\begin{document}
\maketitle
\vspace{-2.5em}
\begin{center}
Bayley Knights\textsuperscript{1}, $^{*}$Erick Giovani Sperandio Nascimento\textsuperscript{1,2,3}\\[0.8em]
{\small
\textsuperscript{1}School of Computer Science and Electronic Engineering, Faculty of Engineering and Physical Sciences, University of Surrey, Guildford, GU2 7XH, United Kingdom.\\
\textsuperscript{2}Surrey Institute for People-Centred Artificial Intelligence, Faculty of Engineering and Physical Sciences, University of Surrey, Guildford, GU2 7XH, United Kingdom. \\
\textsuperscript{3}Stricto Sensu Department, SENAI CIMATEC University, Salvador, Bahia, Brazil.\\
$^{*}$Corresponding author.\\
Email addresses: bayleyknights05@gmail.com (B. Knights); erick.sperandio@surrey.ac.uk, erick.sperandio@fieb.org.br (E. G. Sperandio Nascimento).
}
\end{center}
\vspace{1em}

\begin{abstract}
Data-driven emulators of numerical weather prediction (NWP), such as Pangu-Weather, FuXi, the European Centre for Medium-Range Weather Forecasts (ECMWF) Artificial Intelligence Forecasting System (AIFS) and Google WeatherNext 2, now rival operational physics-based systems at a fraction of the inference cost, and Microsoft's Aurora extends the approach to particulate air pollution. Their outputs, however, are global gridded fields that need dedicated compute infrastructure, analysis-grade input data and domain expertise to use, so they rarely reach the people whose decisions depend on weather and air quality. Existing language-model systems in the atmospheric sciences either assist scientists working with archived data or answer from documents, observations or a single conventional forecast service. This paper presents NimbusAI, to the authors' knowledge the first multi-agent artificial intelligence (AI) system for the atmospheric sciences that couples open-weight language models, from small language models (SLMs) to large language models (LLMs), with several open-weight AI weather and air quality forecasting models running on infrastructure the operator controls, and delivers their forecasts to non-expert users through natural language. A declarative registry makes six forecast sources interchangeable at runtime: conventional NWP, two hosted AI emulators, and Pangu-Weather, FuXi and Aurora run on-premise as scheduled batch jobs. Each source declares, field by field, whether a value is predicted, derived, borrowed from another model with attribution, or absent, and a missing value is reported as missing instead of being filled in. On a seven-block stress set, all 14 control answers on the default configuration were grounded in the retrieved data, against 12 of 14 when the same pipeline ran on laptop-class SLMs, and specialist selection reached an F1 score of 0.987 with perfect recall. Six post-hoc verification mechanisms changed the result by a single answer, so they disclose defects but do not prevent them; the changes that improved grounding were made in how sources and their capabilities are described to the agents.

\end{abstract}

\section{Introduction}\label{sec:1}

Weather and air quality affect a wide range of everyday and institutional decisions, from whether a person with a respiratory condition should exercise outdoors to how a local authority schedules construction work or issues public health advice. The link between short-term exposure to particulate matter and gaseous pollutants and adverse health outcomes is well established, and exposure can be substantial even for groups such as school children in urban areas~\cite{r1}. Exposure is also spatially uneven within cities, which makes local information more valuable~\cite{r2}. The value of atmospheric information therefore depends on its physical accuracy and also on whether it reaches the person making the decision in a form they can act on.

The scientific side of this problem has changed quickly. For decades, skilful medium-range forecasting was the preserve of numerical weather prediction (NWP), which integrates the governing equations of the atmosphere over a global grid on supercomputers available to a small number of national centres. Since 2023, data-driven emulators trained on reanalysis archives have shown comparable or better skill at a small fraction of the inference cost. Pangu-Weather~\cite{r3} and GraphCast~\cite{r4} established the result for deterministic medium-range weather. FourCastNet~\cite{r5} extended it with adaptive Fourier neural operators, spherical Fourier neural operators~\cite{r6} adapted the approach to the geometry of the sphere, and FuXi~\cite{r7} introduced a cascade of models tuned to different parts of a 15-day window. The European Centre for Medium-Range Weather Forecasts (ECMWF) brought its own data-driven system, the Artificial Intelligence Forecasting System (AIFS)~\cite{r8}, into operational use. Google's work on probabilistic machine learning forecasting~\cite{r9} led to the WeatherNext family, whose current version, WeatherNext 2~\cite{r10}, produces calibrated ensembles with large member counts, and Microsoft's Aurora~\cite{r11} extended the approach to atmospheric composition from a single foundation model.

Even where their weights are openly released, these models remain out of reach for non-specialists. Their outputs are multi-dimensional arrays on global grids, in physical base units and indexed by lead time rather than by local date and time. Running them requires dedicated compute hardware, in practice usually graphics processing units (GPUs), together with initial conditions from services such as ECMWF's fifth-generation reanalysis (ERA5)~\cite{r12} or the Copernicus Atmosphere Monitoring Service (CAMS)~\cite{r13}, and familiarity with scientific data formats. A person asking whether tomorrow afternoon suits a run cannot use any of this directly. What they use instead is a consumer weather application with a fixed layout, usually driven by one conventional provider, that cannot reason across meteorology, air quality and the activity in question together.

Large language models (LLMs) offer a way to bridge this gap. Agentic architectures, meaning LLMs equipped with tools, structured outputs and multi-step coordination, make it possible to decompose a natural-language request, retrieve the data it implies and write an answer. ReAct~\cite{r14} showed that a model can interleave reasoning with tool use, Reflexion~\cite{r15} that an agent can critique and revise its own output, and Mixture-of-Agents~\cite{r16} that several models can be combined to improve a single answer. The main obstacle is reliability. LLMs hallucinate, producing fluent but unfounded statements~\cite{r17}, and in a domain where an invented rainfall figure or pollutant level may inform a health-relevant decision, a confident but wrong answer can be worse than no answer at all. For this reason, grounding was treated as an architectural requirement from the start of this work.

Recent work has begun to apply such systems to the atmospheric sciences, but in narrower forms than this problem requires. Some ground a language model in documents, as ChatClimate~\cite{r18} does with climate assessment reports, or in historical observations, as VayuChat~\cite{r19} does for air quality. Zephyrus~\cite{r20} gives a single agent access to an artificial intelligence (AI) weather model and an archive of past data to assist weather scientists, and AI-Meteorologist~\cite{r21} uses several agents to write forecast reports from a conventional forecast service through a proprietary hosted model. None of these makes several AI forecasting models available to non-expert users through natural language, with every value traceable to the model that produced it (Section 2.5).

This paper presents NimbusAI, a multi-agent AI platform built around that requirement. To the authors' knowledge, it is the first multi-agent AI system for the atmospheric sciences that combines open-weight language models, from small language models (SLMs) of 1.5 billion parameters to LLMs of 30 billion, with open-weight AI weather and air quality forecasting models running on infrastructure the operator controls, and delivers their forecasts to non-expert users through natural language. Its contribution sits at the orchestration and integration layer: state-of-the-art forecasting models, whether reached through hosted application programming interfaces (APIs) or executed on local compute infrastructure, are inserted behind a single abstraction, with every field's provenance declared and every served source recorded. The platform reached this form in four stages, beginning as a laptop prototype with locally trained forecasting models and SLMs surrounded by heavy scaffolding, and the paper follows that path, because what was built, removed and withdrawn along the way is part of the evidence for the final design.

The main novelty aspects of this work are:

\begin{itemize}
  \item The combination, in one system, of open-weight language models ranging from SLMs to LLMs with several open-weight AI weather and air quality forecasting models, all running on infrastructure the operator controls.
  \item A declarative source registry that makes conventional NWP, hosted AI emulators and on-premise AI models interchangeable at runtime, so that a new model is added mainly by declaring it, and a model reached over the Hypertext Transfer Protocol (HTTP) needs no new code at all.
  \item A batch-cache design that lets forecasting models with inference times of up to an hour answer conversational queries, typically within a minute.
  \item A field-level declaration of every value as predicted, derived, borrowed or absent, so that sparse model output never becomes a fabricated answer.
  \item A measured account of deterministic scaffolding and post-hoc verification, tested with language models of different capacity.
\end{itemize}

To achieve this, the research sets the following objectives, which aim to:

\begin{enumerate}
  \item Design a forecast abstraction layer that dispatches to hosted AI emulators, on-premise AI models and conventional NWP behind one interface, with explicit provenance.
  \item Integrate at least one state-of-the-art model from each access class, covering both meteorology and particulate air quality, and serve compute-intensive models to an interactive system without manual data preparation.
  \item Implement and compare three orchestration strategies over identical tooling.
  \item Establish a testable criterion for admitting deterministic scaffolding, and evaluate how language model capacity, from SLMs to LLMs, affects the need for it.
  \item Design the platform for human oversight, so that its decomposition is visible, its configuration can be changed at runtime and its answers can be rated against the configuration that produced them.
  \item Evaluate specialist selection, grounding and latency, and measure how effective the verification mechanisms are in practice.
\end{enumerate}

The rest of this paper is organised as follows. Section 2 reviews related studies and sets out the research gaps and contributions. Section 3 describes the methodology: the design considerations, the four development stages, the system architecture, the forecast abstraction layer, the orchestration modes, the verification mechanisms, transparency and oversight, a worked example and the evaluation design. Section 4 presents the results and discussion: the integrated sources and their trade-offs, the effect of model capacity, specialist selection, latency, grounding, the defects found during evaluation, two case studies and the limitations of the work. Section 5 concludes the paper and outlines future work. Appendix A describes the web application and Appendix B shows example interactions.

\section{Related Studies}\label{sec:2}

This section reviews intelligent agents and the recent LLM resurgence (Section 2.1), agentic orchestration patterns (Section 2.2), data-driven atmospheric forecasting (Section 2.3), grounding and hallucination control (Section 2.4) and existing platforms and LLM-based systems for the atmospheric sciences (Section 2.5), before setting out the research gaps (Section 2.6) and the contributions of this work (Section 2.7).

\subsection{Intelligent agents and the large language model resurgence}\label{sec:2.1}

The idea of an intelligent agent, an entity that perceives its environment and acts on it in pursuit of goals, long predates current language models and is one of the foundations of the field~\cite{r22}. Systems in which several such agents coordinate have an equally long history~\cite{r23}. Architectures such as the Belief-Desire-Intention model~\cite{r24} and Brooks's subsumption approach~\cite{r25} formalised several patterns that agentic systems still use.

What has changed is the capability of the component choosing the actions. Transformer-based language models~\cite{r26} do not reason in the formal sense; they predict tokens from patterns learnt in pre-training. When instruction-tuned and given suitable scaffolding, however, they produce output that resembles step-by-step problem solving closely enough to be useful. This becomes more reliable when the model is given external tools, so it does not guess facts it can look up, structured outputs, so code can parse the result, and retrieved context, so it is conditioned on relevant information rather than memory alone. Model families including GPT~\cite{r27}, Claude~\cite{r28}, Llama~\cite{r29} and Qwen~\cite{r30} now show tool use and structured-output generation strong enough for deployment, and a recent review of transformer-based foundation models documents both the breadth of this capability and its recurring failure modes~\cite{r31}.

\subsection{Agentic architectures and orchestration patterns}\label{sec:2.2}

Several orchestration patterns shape the present design. Frameworks such as LangChain~\cite{r32} support single-agent designs, which are easier to debug but place the whole burden on one model, and multi-agent designs, which allow specialisation and cross-checking at the cost of more LLM calls; CrewAI organises the latter around role-based agents~\cite{r33}. Plan-and-Solve prompting~\cite{r34} separates decomposition from execution, whereas ReAct~\cite{r14} interleaves reasoning, action and observation in one loop; planner-executor pipelines can commit early to a plan that later results invalidate, and pure ReAct loops can wander on smaller models. Reflexion~\cite{r15} adds a critique-and-rewrite step, Mixture-of-Agents~\cite{r16} combines several parallel drafts, and Toolformer~\cite{r35} showed that models can learn to call external APIs to ground their answers, a direct ancestor of the data injection used here.

Memory in such systems is usually layered: working memory within a query, conversation memory within a session, and an optional cross-session layer that retrieves similar past entries from a vector store such as ChromaDB~\cite{r36}, which applies the retrieval-augmented pattern~\cite{r37} to a user's own history. Frameworks including LangChain~\cite{r32}, CrewAI~\cite{r33}, AutoGen~\cite{r38} and the Model Context Protocol~\cite{r39} have made such systems much easier to build. CrewAI is used here for its role-based agent configuration, its explicit sequential and hierarchical processes, and its support for locally hosted models.

A recurring limitation of this literature is that evaluation is dominated by reasoning benchmarks, and deployed, domain-grounded applications are rarely evaluated. Complete systems connecting agentic orchestration to authoritative live data, with explicit factual verification, remain rare, and their software engineering is under-reported. Publishing research software as a contribution in its own right, as in the validated reinforcement learning environment for hybrid renewable energy systems in~\cite{r40}, is a useful precedent for the kind of contribution made here.

\subsection{Data-driven forecasting for weather and atmospheric composition}\label{sec:2.3}

At the operational end of atmospheric forecasting sit physics-based NWP systems, whose skill comes largely from data assimilation. Mesoscale configurations of these systems remain the standard tool for regional meteorological and dispersion studies. Their performance has been evaluated for wind speed at several sites in a tropical region~\cite{r41}, and their sensitivity to urban parameterisation has been studied for coastal-urban meteorology~\cite{r42}.

Statistical and machine learning methods occupy a middle ground. Autoregressive integrated moving average (ARIMA) models~\cite{r43} capture trend and seasonality, Prophet~\cite{r44} handles missing data but oversmooths short-horizon variation, and gradient-boosted trees such as XGBoost~\cite{r45} and LightGBM~\cite{r46}, as well as random forests~\cite{r47}, perform well on tabular regression with lag features. Deep architectures have been applied to particulate matter with wavelet feature augmentation~\cite{r48}, to tropospheric ozone in tropical coastal-urban areas~\cite{r49}, and to wind speed and wind energy with transformers~\cite{r50}. These approaches are usually site-specific: they learn one location's diurnal and seasonal structure well and generalise poorly beyond it.

The most consequential recent development is the class of global emulators trained end to end on reanalysis. Pangu-Weather~\cite{r3} uses a three-dimensional transformer over pressure levels, GraphCast~\cite{r4} a graph neural network on a multi-mesh sphere, FourCastNet~\cite{r5} an adaptive Fourier neural operator, spherical Fourier neural operators~\cite{r6} an operator-learning formulation that respects spherical geometry, and FuXi~\cite{r7} a cascade of three transformers covering successive segments of the forecast window. AIFS~\cite{r8} is the adoption of this approach inside an operational centre, and WeatherNext 2~\cite{r10} provides calibrated ensembles with 64 members at modest cost. Aurora~\cite{r11} extends the foundation-model approach to atmospheric composition and is, to the authors' knowledge, the only open-weight global air quality forecasting model suitable for integration into a third-party system. In this work it is used for surface concentrations of fine and coarse particulate matter (PM2.5 and PM10, particles with aerodynamic diameters below 2.5 and 10 \textmu{}m). These models differ widely in openness, input requirements and output variables, and the papers introducing them rarely discuss what those differences mean for integration. Section 4 reports findings on this point.

\subsection{Grounding and hallucination mitigation}\label{sec:2.4}

Retrieval-augmented generation~\cite{r37} showed that grounding answers in retrieved content substantially reduces unfounded generation, because the model's task changes from recall to composition over supplied inputs. The principle extends naturally to tool output: if every number shown to the user is fetched from an authoritative source and injected into the context, the model never has to produce a figure from memory.

Practice beyond this baseline is less settled. Deployed systems commonly add schema validation, consistency checks between agents, self-critique loops and post-generation fact-checking, but the literature offers no principled account of which of these are needed, under what conditions and at what cost. Verification stacks are usually reported as a single block whose necessity is assumed without being tested, and the influence of the underlying model's capacity is rarely isolated. Work on trustworthy AI has shown that deployed systems need systematic, metric-level scrutiny, both in identifying bias in machine learning models~\cite{r51} and in choosing which fairness metrics to report~\cite{r52}. The same discipline has not yet been applied to agentic scaffolding.

\subsection{Existing platforms and LLM-based systems for the atmospheric sciences}\label{sec:2.5}

Consumer platforms present forecasts in fixed graphical layouts. Examples include the Met Office application~\cite{r53}, Apple Weather~\cite{r54}, Weather.com~\cite{r55}, AccuWeather~\cite{r56} and Windy~\cite{r57}. They are polished and broad in coverage, but they do not support natural-language interaction or reason across weather, air quality and activity suitability together. Air quality services such as IQAir~\cite{r58} and UK-AIR, run by the Department for Environment, Food and Rural Affairs of the United Kingdom (UK)~\cite{r59}, provide indices and readings without conversational access, and the Copernicus data stores~\cite{r60} offer comprehensive datasets that presuppose technical expertise.

Language models have recently been applied to the atmospheric sciences in several ways. ChatClimate~\cite{r18} grounds a hosted LLM in the Intergovernmental Panel on Climate Change (IPCC) assessment reports through retrieval-augmented generation, and ClimSight~\cite{r61} uses an LLM to turn climate data into local climate information for non-specialists. AirGPT~\cite{r62} draws on a curated corpus of peer-reviewed literature to give air quality assessments and management recommendations, while VayuChat~\cite{r19} lets users query historical air quality observations in natural language by having an LLM write and run analysis code. Closer to the present work, Zephyrus~\cite{r20} gives a single LLM agent a code environment with access to the WeatherBench 2 archive~\cite{r63}, a transformer-based AI weather model and a climate simulator, and is aimed at weather scientists. ClimAgent~\cite{r64} coordinates several agents to carry out open-ended climate research tasks over historical databases, and AI-Meteorologist~\cite{r21} uses a fixed pipeline of specialised agents built on a proprietary hosted model to turn a conventional forecast service into written forecast reports; a later version from the same group adds hierarchical context and keyword-based validation~\cite{r65}. On the foundation-model side, ClimaX~\cite{r66} introduced a single model for a range of weather and climate tasks.

Table 1 compares these systems with NimbusAI. Each covers part of the problem, but none combines several cooperating agents, several interchangeable AI forecasting models for both weather and air quality, open-weight language models hosted on the operator's own infrastructure and live forecasts delivered to non-expert users. None of them addresses the orchestration and provenance questions that arise when heterogeneous forecasting technologies share one interface.

\begin{table}[htbp]
\footnotesize\setlength{\tabcolsep}{4pt}
\caption{Comparison of LLM-based systems for the atmospheric sciences with NimbusAI. `Answers drawn from' gives the data the language model uses when it answers. `AI forecasting models run' counts data-driven forecasting models executed or queried by the system itself, as opposed to archived, observational or document data. Entries are taken from the cited publications.}\label{tab:1}
\begin{tabular}{@{}>{\RaggedRight\arraybackslash}p{\dimexpr 0.189\linewidth-2\tabcolsep\relax}>{\RaggedRight\arraybackslash}p{\dimexpr 0.164\linewidth-2\tabcolsep\relax}>{\RaggedRight\arraybackslash}p{\dimexpr 0.174\linewidth-2\tabcolsep\relax}>{\RaggedRight\arraybackslash}p{\dimexpr 0.149\linewidth-2\tabcolsep\relax}>{\RaggedRight\arraybackslash}p{\dimexpr 0.101\linewidth-2\tabcolsep\relax}>{\RaggedRight\arraybackslash}p{\dimexpr 0.224\linewidth-2\tabcolsep\relax}@{}}
\toprule
\textbf{System} & \textbf{Agent design} & \textbf{Answers drawn from} & \textbf{AI forecasting models run} & \textbf{Air quality} & \textbf{Intended users and output} \\
\midrule
ChatClimate~\cite{r18} & Single LLM with retrieval & IPCC assessment reports & None & No & General public; conversational answers \\
ClimSight~\cite{r61} & LLM with data retrieval & Climate data and local geographic information & None & No & Non-specialists; local climate summaries \\
AirGPT~\cite{r62} & LLM grounded in literature & Curated scientific literature; basic data analysis & None & Yes & Practitioners; assessments and recommendations \\
VayuChat~\cite{r19} & Single LLM writing analysis code & Historical air quality observations & None & Yes & Policymakers and public; charts and text \\
ClimAgent~\cite{r64} & Several cooperating agents & Historical climate databases and literature & None reported & No & Climate researchers; research reports \\
Zephyrus~\cite{r20} & Single agent with code execution & WeatherBench 2 archive & One weather model & No & Weather scientists; analysis answers \\
AI-Meteorologist~\cite{r21} & Several agents in a fixed pipeline & Conventional forecast API & None & No & General audience; written forecast reports \\
NimbusAI (this work) & Router and three specialists; three orchestration modes & Six forecast sources behind one registry & Five: three on-premise, two hosted & Yes (PM2.5, PM10) & Non-expert users; conversational answers with provenance \\
\bottomrule
\end{tabular}
\end{table}

\subsection{Research gaps}\label{sec:2.6}

While previous studies have made significant progress in both agentic AI and data-driven atmospheric forecasting, several research gaps remain.

\begin{enumerate}
  \item There is a delivery gap for state-of-the-art atmospheric AI. Openly released emulators and composition models need dedicated compute infrastructure and specialist expertise to use, recent LLM-based systems in the domain answer from documents, observations, archives or a single conventional forecast service (Section 2.5), and no documented platform makes several of these models available at once to non-expert users through natural language.
  \item There is no source-agnostic abstraction spanning heterogeneous forecasting technologies. Existing systems commit to one provider or model class, and no published architecture makes hosted AI emulators, locally executed AI models and conventional NWP interchangeable at runtime with provenance preserved.
  \item The necessity of deterministic scaffolding in agentic pipelines is usually assumed and seldom tested. Verification stacks are reported as a whole, the contribution of each mechanism is not measured, model capacity is rarely controlled for, and there is no criterion for deciding whether a mechanism belongs in the pipeline at all.
  \item End-user atmospheric tools do not reason across weather, air quality and activity suitability together, which leaves users to combine separate sources themselves.
  \item The provenance of reported AI system components is often unverified. Vendor branding is carried into documentation and publications without being checked against primary sources, which puts reproducibility and the integrity of reporting at risk.
  \item The trade-off between a model's forecast skill and its usefulness behind an interface is not addressed. Models are compared on verification scores, yet answer quality in a delivered system also depends on native time step, the breadth of output fields and whether the model runs on the available hardware.
  \item Integration feasibility for pretrained atmospheric models is under-reported. Initialisation data availability, the mismatch between sparse emulator output and interfaces built for post-processed NWP output, and the handling of fields a model does not predict all decide whether integration succeeds, yet they are rarely discussed.
\end{enumerate}

\subsection{Our work and contributions}\label{sec:2.7}

This work addresses these gaps through the design, implementation and evaluation of NimbusAI. The approach is innovative in seven ways:

\begin{enumerate}
  \item The development of a source-agnostic forecast abstraction layer spanning three classes of forecasting technology. Six sources, namely Open-Meteo~\cite{r67} as conventional NWP, WeatherNext 2 and AIFS as hosted AI emulators, and Pangu-Weather, FuXi and Aurora as on-premise AI models, sit behind one dispatch interface with one data contract. A declarative registry holds one entry per model, each answer is tagged with the source that served it, and a generic HTTP adapter allows a further model to be added by configuration alone.
  \item A batch-cache architecture that makes compute-intensive AI models usable in a conversational system. On-premise models with inference times of up to an hour run as scheduled whole-region batch jobs, and a read-only cache layer performs spatial selection and temporal interpolation at request time. Caches are checked and refreshed on launch, and the forecast coverage remaining for each source is shown to the user.
  \item A field-level capability declaration that separates predicted, derived, borrowed and absent values. Derived fields are labelled as estimates, borrowed fields carry the name of the model that produced them, and absent fields stay absent from the cache to the answer, so that sparse emulator output can populate an interface built for post-processed NWP output without anything being fabricated.
  \item An admissibility criterion and tier model for post-hoc verification, together with a measurement of how well it works. A mechanism is admitted only if it runs after a valid output exists, each mechanism has a fixed tier (log, disclose, or regenerate once), and every mechanism records its detections, misses, false positives and repairs on every run.
  \item A comparison of three orchestration strategies over identical tooling, in which a bespoke pipeline, a framework-native sequential mode and a framework-native hierarchical mode share the same tools, sources and evaluation harness, so that orchestration is the only variable under test.
  \item A provenance-verification protocol applied to the platform's own components, which corrected a mislabelled source, disproved an inherited code comment and led to the withdrawal of several of the project's own earlier figures.
  \item A complete, containerised and reproducible platform with an interface designed for human oversight. The system runs under a workload manager on shared accelerator hardware and, separately, on a laptop without one, where the on-premise sources report themselves as unavailable instead of failing. Every answer carries an auditable step log, and every rating is stored with the configuration that produced it.
\end{enumerate}

Table 2 maps each research gap to the contributions that address it, the objectives in Section 1 that put them into practice, and the sections where the evidence is reported.

\begin{table}[htbp]
\small\setlength{\tabcolsep}{4pt}
\caption{Mapping between the research gaps of Section 2.6, the contributions of Section 2.7 and the objectives of Section 1. G, C and O denote the numbered gaps, contributions and objectives; the last column gives the sections in which each gap is addressed and the supporting evidence is reported.}\label{tab:2}
\begin{tabular}{@{}>{\RaggedRight\arraybackslash}p{\dimexpr 0.218\linewidth-2\tabcolsep\relax}>{\RaggedRight\arraybackslash}p{\dimexpr 0.305\linewidth-2\tabcolsep\relax}>{\RaggedRight\arraybackslash}p{\dimexpr 0.189\linewidth-2\tabcolsep\relax}>{\RaggedRight\arraybackslash}p{\dimexpr 0.150\linewidth-2\tabcolsep\relax}>{\RaggedRight\arraybackslash}p{\dimexpr 0.138\linewidth-2\tabcolsep\relax}@{}}
\toprule
\textbf{Gap} & \textbf{How NimbusAI addresses it} & \textbf{Contributions} & \textbf{Objectives} & \textbf{Evidence} \\
\midrule
G1. Delivery of state-of-the-art atmospheric AI & Six sources, three run on-premise, reachable through natural language via a batch cache & C1, C2, C7 & O1, O2, O5 & Sections 3.4, 4.1, 4.2 \\
G2. No source-agnostic abstraction & Declarative registry and one data contract across NWP, hosted emulators and on-premise models & C1, C3 & O1, O2 & Sections 3.4.1, 3.4.9, 4.1 \\
G3. Scaffolding necessity untested & Admissibility criterion, guards with fixed tiers and per-run outcome logging, tested at two model capacities & C4, C5 & O3, O4, O6 & Sections 3.6, 4.3, 4.6 \\
G4. No joint multi-domain reasoning & Router selects weather, air quality and activity specialists whose findings are combined in one answer & C5, C7 & O3, O6 & Sections 3.5, 3.8, 4.4 \\
G5. Unverified provenance & Provenance protocol applied to the platform's own components and earlier figures & C6 & O5, O6 & Sections 4.7, 4.9 \\
G6. Skill versus usefulness & Sources compared on native step, field breadth and hardware needs as well as skill & C1, C3 & O2 & Sections 3.4.7, 4.2 \\
G7. Integration feasibility under-reported & Integration defects, input availability and field absence reported and handled explicitly & C2, C3, C6 & O2 & Sections 3.4.5, 3.4.8, 4.8 \\
\bottomrule
\end{tabular}
\end{table}

\section{Methodology}\label{sec:3}

This section covers the design considerations (Section 3.1), the development stages (Section 3.2), the system architecture and computational environment (Section 3.3), the forecast abstraction layer (Section 3.4), the three orchestration modes (Section 3.5), the verification mechanisms (Section 3.6), transparency and human oversight (Section 3.7), a worked example (Section 3.8) and the evaluation design (Section 3.9). The web application is described in Appendix A.

\subsection{Design considerations}\label{sec:3.1}

Five design principles drove the implementation. Two of them, modularity and replaceability, concern how the system is built; grounding and explainability concern what the user receives; and the preference for established components concerns where the research contribution lies. Table 3 states what each principle requires, how it is realised in NimbusAI and where its effect is examined in this paper.

\begin{table}[htbp]
\small\setlength{\tabcolsep}{4pt}
\caption{The five design principles of NimbusAI. For each principle the table gives what it requires of the system, how it is realised in the implementation, and the sections in which its effect is described or measured.}\label{tab:3}
\begin{tabular}{@{}>{\RaggedRight\arraybackslash}p{\dimexpr 0.210\linewidth-2\tabcolsep\relax}>{\RaggedRight\arraybackslash}p{\dimexpr 0.266\linewidth-2\tabcolsep\relax}>{\RaggedRight\arraybackslash}p{\dimexpr 0.369\linewidth-2\tabcolsep\relax}>{\RaggedRight\arraybackslash}p{\dimexpr 0.155\linewidth-2\tabcolsep\relax}@{}}
\toprule
\textbf{Principle} & \textbf{What it requires} & \textbf{How it is realised in NimbusAI} & \textbf{Where examined} \\
\midrule
1. Modularity over a single monolithic agent & Each agent and forecast source sits behind a small, well-defined interface, so components can be developed, tested and replaced independently & Language models, orchestration frameworks and forecasting engines were all swapped during the project without redesigning unrelated parts & Sections 3.2, 3.4.2 \\
2. Replaceability over fixed configuration & Every LLM role and every forecast source can be changed at runtime & Per-role model assignment and a common source interface let orchestration mode, model tier and source each be varied while the others are held constant & Sections 3.5.5, 4.3 to 4.6 \\
3. Grounding over generative answers & Every number returned to the user comes from a retrieved source, never from a model's parametric memory & Tools build their output from retrieved data, and a field a source does not provide stays absent and is never filled with a plausible value & Sections 3.4.9, 4.6 \\
4. Explainability over a black-box response & Every answer can be audited by the user & Each query produces a structured pipeline trace and a per-step log, shown as an expandable drawer; this was also the main debugging tool & Section 3.7, Appendix A \\
5. Established components over bespoke ones & Bespoke work is limited to what the paper contributes & Published, independently validated forecasting models replace a locally trained forecaster, and orchestration uses documented framework primitives that can be reproduced with standard tools & Sections 3.4.1, 3.5.2 \\
\bottomrule
\end{tabular}
\end{table}

\subsection{Development stages}\label{sec:3.2}

The platform was built in four stages, summarised in Table 4. Each stage was a response to what the previous one revealed, and the rest of this section refers back to them.

\begin{table}[htbp]
\small\setlength{\tabcolsep}{4pt}
\caption{Development stages of NimbusAI, from the laptop prototype (Stage 1) to the evaluated server deployment (Stage 4). Each row gives the hardware and language models used, how forecasts were produced, how orchestration and verification were built, and what was evaluated. Stages 2 and 3 ran largely in parallel.}\label{tab:4}
\begin{tabular}{@{}>{\RaggedRight\arraybackslash}p{\dimexpr 0.174\linewidth-2\tabcolsep\relax}>{\RaggedRight\arraybackslash}p{\dimexpr 0.186\linewidth-2\tabcolsep\relax}>{\RaggedRight\arraybackslash}p{\dimexpr 0.229\linewidth-2\tabcolsep\relax}>{\RaggedRight\arraybackslash}p{\dimexpr 0.243\linewidth-2\tabcolsep\relax}>{\RaggedRight\arraybackslash}p{\dimexpr 0.168\linewidth-2\tabcolsep\relax}@{}}
\toprule
\textbf{Stage} & \textbf{Hardware and models} & \textbf{Forecasting} & \textbf{Orchestration and verification} & \textbf{Evaluation} \\
\midrule
1. Prototype & Consumer laptop, no GPU; small local models through Ollama~\cite{r68}, with GroqCloud~\cite{r69} used for cloud inference until its free-tier limits applied & Open-Meteo and OpenAQ~\cite{r70} data; five locally trained engines and a weighted ensemble; a language-model predictor beyond the 16-day horizon & CrewAI linear pipeline, then a custom sequential pipeline, then CrewAI Hierarchical, then Nimbus Brain with peer dialogue, critics and an eight-layer verifier stack & Forecast error, routing on 40 queries and grounding on 15 queries, later withdrawn \\
2. Server migration and model integration & Faculty GPU server under Slurm~\cite{r71} and Apptainer~\cite{r72} & Local engines retired; WeatherNext 2, Aurora, Pangu-Weather, FuXi and AIFS integrated behind a registry; batch cache; FuXi precipitation rejected & New sources wired into every orchestration path; resolved source recorded on every answer & Each source verified end to end against live retrieval \\
3. Orchestration rebuild & Server-tier models of 7 to 30 billion parameters & Cache self-provisioning and extraction versioning & CrewAI Sequential and Hierarchical rebuilt from framework primitives; scaffolding reviewed against an admissibility criterion; Guards toggle & Earlier harnesses audited; three figures withdrawn \\
4. Evaluation and hardening & Server and laptop tiers & Field capability declarations; borrowed rainfall; absence carried to the answer; coverage reporting & Six guards with fixed tiers and per-run logging; revised interface & Stress-set grounding, routing and latency; scorer and harness defects found and fixed \\
\bottomrule
\end{tabular}
\end{table}

Stage 1 was the undergraduate project from which this work grew~\cite{r73}. It was developed on a laptop that could host language models of only a few billion parameters and could not run any of the AI forecasting models. Small models hallucinated often and chose tools unreliably, so the prototype accumulated deterministic scaffolding around every model call, and its forecasting was done by models trained locally on reanalysis data (Sections 3.4.2 and 3.5.1). A review of the prototype then changed the role of forecasting in the project. Defending a home-grown forecaster to reviewers would distract from the orchestration, so Stage 2 replaced the local engines with published, independently validated models, which in turn required dedicated accelerator hardware. The move to the faculty server also made much larger language models available, and Stage 3 used them to ask whether the Stage 1 scaffolding was still needed, rebuilding the orchestration from framework primitives. Stages 2 and 3 ran largely in parallel. Stage 4 replaced the Stage 1 evaluation, whose figures did not survive audit (Section 4.7), with instruments driven against the live system, and fixed the defects those instruments exposed.

\subsection{System architecture and computational environment}\label{sec:3.3}

The platform has three tiers. The presentation tier is a React~\cite{r74} single-page application handling the conversation, locations, forecast panels, saved chats and settings. The application tier is a Django~\cite{r75} REST Framework backend exposing the conversational, forecast and configuration endpoints. The orchestration tier coordinates the multi-agent pipeline that processes every query, using CrewAI~\cite{r33} primitives in two of its three modes. Conversational responses are streamed as Server-Sent Events so that pipeline steps appear as they happen. Language models are served locally through Ollama~\cite{r68}, so the user's question never leaves the deployment; only forecast retrieval reaches an external API. The orchestration tier reaches two kinds of downstream service, namely external forecast APIs and a local cache of forecasts produced by on-premise inference, and the forecast abstraction layer (Section 3.4) presents both through one interface. Figure 1 shows the architecture in its default mode, and Figure 2 shows the forecast source layer.

\begin{figure}[htbp]
\centering
\includegraphics[width=1.00\linewidth]{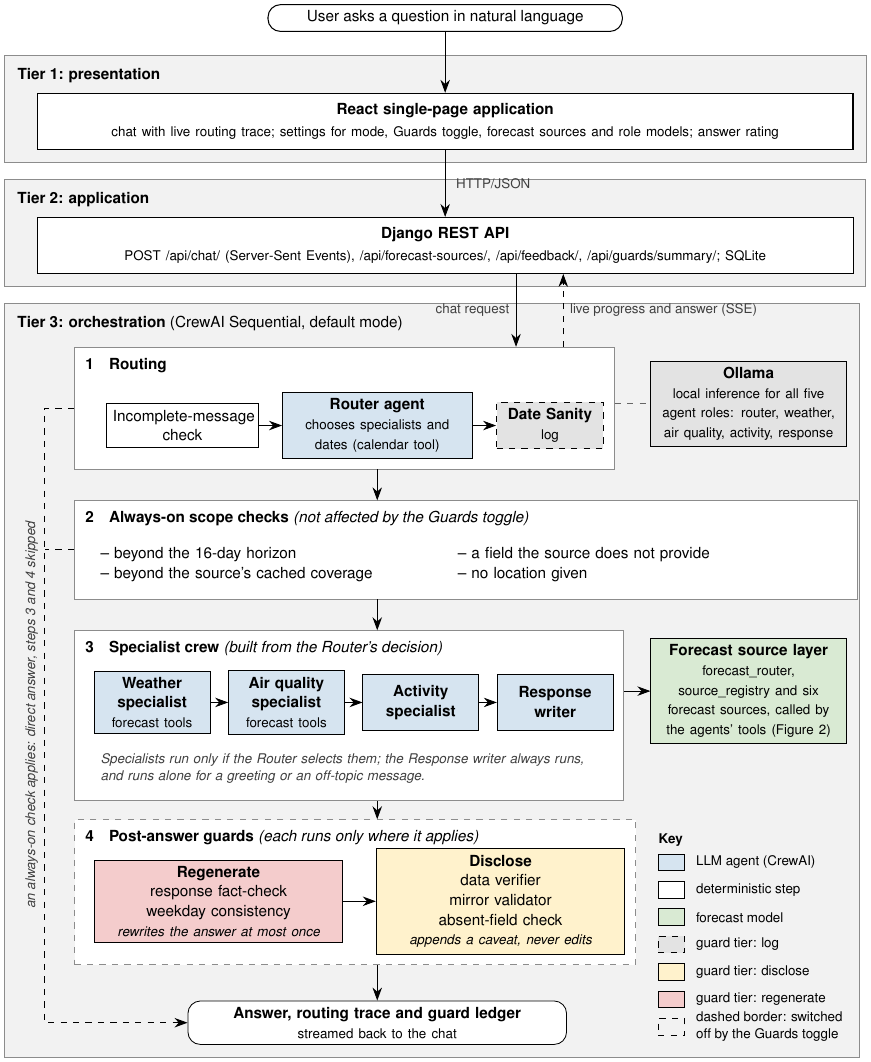}
\caption{System architecture of NimbusAI in its default mode (CrewAI Sequential). A question passes from the React interface (Tier 1) through the Django REST API (Tier 2) to the orchestration tier (Tier 3), where routing, always-on scope checks, the specialist crew and the post-answer guards run in turn, with all five agent roles served locally through Ollama. Guard colours give their tier: log (grey), disclose (yellow) and regenerate (red). The forecast source layer that the specialists call is shown in Figure 2.}\label{fig:2}
\end{figure}

\begin{figure}[htbp]
\centering
\includegraphics[width=1.00\linewidth]{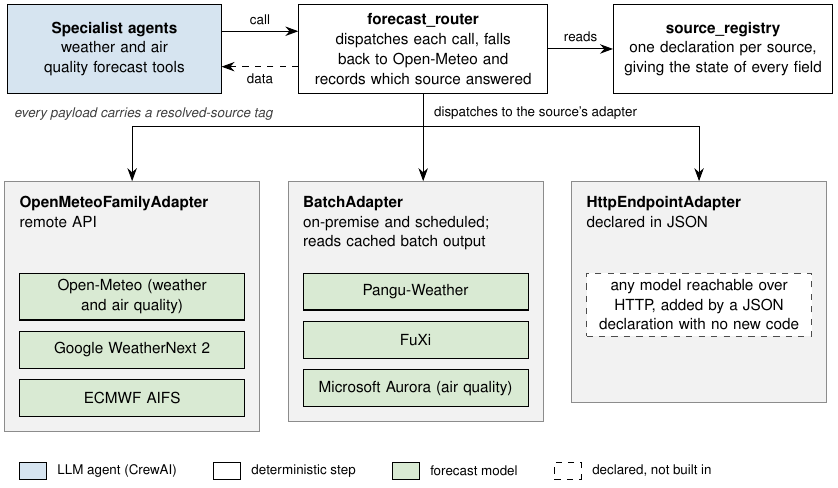}
\caption{Forecast source layer of NimbusAI. Specialist agents call the forecast router, which reads the source registry and dispatches each request to one of three adapters: a remote API adapter for Open-Meteo, Google WeatherNext 2 and ECMWF AIFS; a batch adapter that reads the cached output of the on-premise models (Pangu-Weather, FuXi and Aurora); and an HTTP endpoint adapter through which a further model can be declared in JavaScript Object Notation (JSON) without code. Every payload carries a resolved-source tag, and the router falls back to Open-Meteo when a source cannot answer.}\label{fig:3}
\end{figure}

The Stage 1 laptop had 16 GB of memory and integrated graphics. The faculty server used from Stage 2 onwards has an NVIDIA RTX 6000 Ada Generation GPU with 48 GB of memory, operated under the Slurm workload manager~\cite{r71} with Apptainer~\cite{r72} containers. On the laptop a multi-domain query could take more than fifteen minutes; on the server it usually completes in under a minute. The shorter turnaround is what made systematic testing practical. With a fifteen-minute wait for each result, design decisions in Stage 1 tended to be made once and then kept, and the scaffolding accumulated under that constraint. Both tiers remain supported, and a Docker~\cite{r76} composition runs the whole platform on a laptop, because a platform intended to run on an organisation's own infrastructure should not silently require research-grade hardware. Nothing in the design depends on a particular type of accelerator: the batch jobs need whatever hardware the chosen forecasting framework supports, and the interactive service needs none.

Three container images are built from definition files kept under version control: a backend image that needs only a central processing unit (CPU), a frontend image served by nginx~\cite{r77}, and an accelerator image, built on NVIDIA's CUDA platform in this deployment and used only by the batch forecasting jobs. Keeping the large and version-sensitive accelerator dependency chain out of the web application stops the interactive service from inheriting its size or fragility. Three constraints of the shared server shaped the design. All compute, including short diagnostic runs, is submitted through the scheduler. The GPU is shared, so language models loaded by other users can hold device memory and contend with the platform's batch jobs, which caused an out-of-memory failure during the project; memory is therefore checked before accelerator work is dispatched. Finally, packages installed into the home directory are visible inside every container that binds it, and one such experiment silently replaced the production image's numerical library with an incompatible version. After that was found and removed, all dependency changes were made only through container definition files.

\subsection{The forecast abstraction layer}\label{sec:3.4}

The abstraction layer is the platform's main technical contribution and the mechanism through which state-of-the-art atmospheric AI becomes available through conversation.

\subsubsection{Source classes, registry and dispatch}\label{sec:3.4.1}

The integrated sources fall into three classes defined by where inference runs. Class A is conventional NWP retrieved over the network, provided by Open-Meteo~\cite{r67}, which blends physics-based models from national centres and is the fallback path. Class B is AI emulators run by a third party and retrieved over the network, requiring no local accelerator, credentials or model weights. Class C is AI models executed on-premise from open weights, requiring accelerator hardware, analysis-grade initial conditions, container-managed dependencies and scheduled execution.

Stage 1 had a fourth class of locally trained engines (gradient-boosted trees, random forests and classical time-series models) fitted per location on historical observations. That class was retired in Stage 2 for two reasons. A locally fitted regressor generalises poorly beyond its training site, so its forecasts would need independent scientific defence before informing a health-relevant judgement, which is a research programme of its own. Keeping a bespoke forecaster inside the platform would also mix two contributions, so that a weakness in the forecasting would undermine the orchestration claim. Using published models makes forecast quality the responsibility of their authors and narrows the platform's claim to what it can demonstrate.

Every source is declared once in a registry that holds its key, labels, settings description, field capabilities, whether it needs on-premise compute, and the adapter that fetches its data. The dispatch module, the agents' trace labels and the settings panel all read from this registry, so they cannot drift apart. A model running elsewhere and reachable over HTTP can be added through a JSON declaration alone, with no code change; a model running inside the codebase needs one adapter class and one registry entry. Before the registry existed, adding a source meant editing six files.

Dispatch exposes daily, hourly and current-conditions retrieval for both weather and air quality. Each call takes a location, a horizon and a source key, and returns a dictionary with the same field names, units and structure whichever source served it, so the specialist tools, the forecast panels and the chart generator work unchanged across all six sources. Every payload also records the source that actually produced the data. Class C sources depend on a cache that may be stale or missing, so dispatch may fall back to Open-Meteo, and the resolved-source field makes that fallback visible to the interface, the trace and the evaluation harness.

\subsubsection{Development sequence}\label{sec:3.4.2}

The source layer reached its final form through a series of substitutions, and the sequence is reported because it is the evidence that the abstraction works.

In Stage 1, Open-Meteo supplied live weather and air quality, with OpenAQ~\cite{r70} station readings used first for air quality where coverage allowed. Open-Meteo needed no credentials or infrastructure, which allowed the agent pipeline and routing to be built against real data while the forecasting question was held constant. The first substitution was a persistence forecast, predicting that tomorrow would equal today. As a forecast this is nearly worthless, but it proved that a second source could be selected at runtime and consumed by every component without modification. A language-model predictor for dates beyond Open-Meteo's sixteen-day horizon served the same demonstrative purpose.

These were followed by five locally trained engines, namely XGBoost~\cite{r45}, LightGBM~\cite{r46}, a random forest~\cite{r47}, ARIMA and its seasonal variant SARIMA~\cite{r43} and Prophet~\cite{r44}, trained on ERA5~\cite{r12} and CAMS reanalysis for one location with lag, rolling and calendar features and a chronological hold-out, and combined into an ensemble weighted by inverse error. They were chosen for their different inductive biases. Pangu-Weather and GraphCast were considered at this stage and excluded because they needed accelerator hardware the laptop did not have. The ensemble worked as an architectural demonstration: a heavier forecasting component, trained offline and consumed through the same interface. Its Stage 1 accuracy figures are not reported here because forecasting is no longer the contribution. The class was retired for the reasons given in Section 3.4.1, and poor accuracy was not one of them.

In Stage 2, published models replaced it in order of infrastructure cost. WeatherNext 2 came first as a hosted emulator, Aurora followed as the first source needing on-premise execution, Pangu-Weather and then FuXi provided on-premise weather models with different native properties, and AIFS was added last at almost no cost. Across these substitutions, spanning a trivial heuristic, a locally trained ensemble, hosted emulators and on-premise AI models, no downstream component was modified. Adding AIFS required a configuration entry and a live check.

\subsubsection{Default and fallback sources}\label{sec:3.4.3}

Open-Meteo produces the most complete answers for most questions. It has the richest field set, including condition codes, wind gusts, ultraviolet index, visibility and a full pollutant set; it provides native hourly values; and it needs no on-premise compute or cache. Despite this, Pangu-Weather is the default weather source and Aurora the default air quality source, with CrewAI Sequential as the default orchestration mode. Open-Meteo is the fallback, used when an on-premise cache is unavailable, on hardware that cannot run the on-premise models, and for questions about current conditions, which no batch forecast can answer. When the backend confirms that an on-premise source's cache is available, the settings panel selects it automatically; otherwise it stays on Open-Meteo and shows the on-premise option as unavailable with the reason.

The reason lies in the purpose of the platform, which is to put state-of-the-art AI forecasting, running on infrastructure the organisation controls, in the hands of people who could not otherwise use it. A configuration that defaulted to a hosted conventional API would give good answers but would show nothing about AI forecasting. The cost is a narrower answer on the default configuration, since raw emulator output lacks several post-processed fields, and Sections 3.4.9 and 4.2 describe how that cost is contained and where it remains. The same reasoning applies to air quality, where Aurora is the default even though Open-Meteo offers a much fuller set of pollutants.

\subsubsection{Hosted AI emulators}\label{sec:3.4.4}

Two Class B sources are reached through Open-Meteo's API, which hosts several data-driven models alongside conventional ones. Google WeatherNext 2 is accessed through the ensemble endpoint, with global coverage at 0.25 degrees, 64 members, a 15-day horizon and twelve-hourly updates. The value shown to the user is the ensemble mean, with the modal value used for the condition code; member spread is retrieved but not yet shown. ECMWF AIFS is accessed through the deterministic endpoint at 0.25 degrees to 15 days, updated six-hourly, and was checked live to produce output distinct from Open-Meteo's default blend. Neither needed new infrastructure, credentials or code paths, which shows the abstraction working at almost no marginal cost.

\subsubsection{On-premise AI models}\label{sec:3.4.5}

Three Class C sources run on the faculty server from open weights. Pangu-Weather~\cite{r3} runs through NVIDIA's Earth2Studio framework~\cite{r78} in its three-hourly variant, producing 129 steps in roughly an hour of inference. FuXi~\cite{r7} runs through the same framework at a six-hourly step over 65 steps, so the horizon is similar but there are half as many output steps. Both are initialised from the Global Forecast System (GFS) analysis~\cite{r79} and computed over a grid covering the whole UK. FuXi publishes relative humidity directly, whereas Pangu-Weather's must be derived, and the two are kept side by side because neither is better for every question (Section 4.2). The labelling of the Pangu-Weather source is the subject of the case study in Section 4.9.

Air quality forecasts come from the air pollution variant of Aurora~\cite{r11}, initialised from CAMS analysis data and producing 33 steps at a twelve-hourly step, about sixteen days. Only its surface PM2.5 and PM10 concentrations are used, both for reporting and for activity judgements. Aurora also predicts several trace gases on pressure levels, but these could not yet be converted into reliable surface concentrations (Section 4.10), so surface gases are declared absent for this source.

Building the CAMS input pipeline took a large share of the integration effort, and two of its defects are described here. For several weeks every request was rejected because the API's request type options had narrowed and its format parameter had been renamed. The Atmosphere Data Store returns a server error for a malformed request, so the script retried what was a permanent error and the failure was misdiagnosed as a service outage. Separately, the requests asked for a 06:00 base time that does not exist, since global composition forecasts run only at 00:00 and 12:00 Coordinated Universal Time (UTC); the pipeline now takes one base run with lead times of zero and six hours.

\subsubsection{Batch cache, coverage and refresh}\label{sec:3.4.6}

Class C sources cannot run inline, since an hour of inference per request is incompatible with conversation and with shared hardware. Inference is therefore decoupled from retrieval. Batch jobs compute forecasts over the whole UK grid and write them to a cache keyed by source and initialisation time, with a manifest describing valid times, variables, grid geometry and the version of the extraction logic that wrote them. A read-only cache reader, shared by all three Class C sources, selects the nearest grid point, interpolates to the requested time resolution and converts to the common schema. The reader never touches the accelerator, which keeps the backend container free of its dependencies, and because a whole grid is cached, any location a user adds works immediately. Figure 3 shows the pipeline.

\begin{figure}[htbp]
\centering
\includegraphics[width=1.00\linewidth]{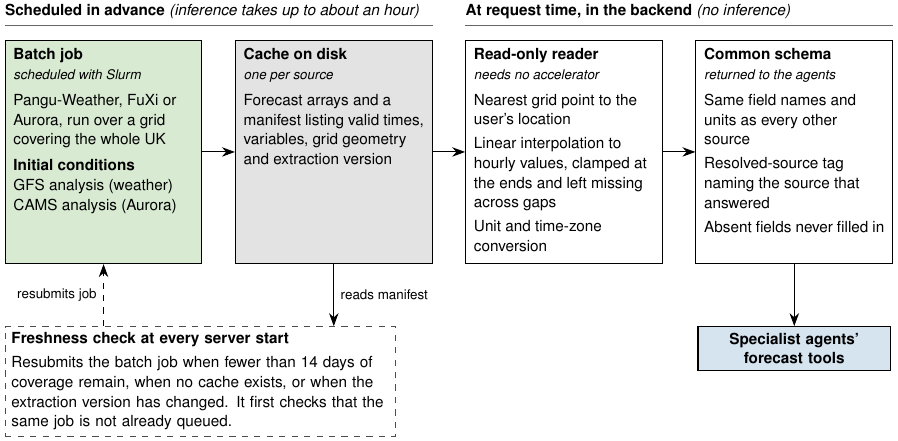}
\caption{Batch inference and cache pipeline for the on-premise (Class C) sources. Scheduled jobs run each model over a grid covering the UK and write forecasts with a manifest of valid times, variables, grid geometry and extraction version. At request time a read-only reader selects the nearest grid point, interpolates to hourly values and converts to the common schema, so no inference runs while the user waits. A freshness check at each server start resubmits a job when fewer than fourteen days of coverage remain, no cache exists or the extraction version has changed.}\label{fig:4}
\end{figure}

Two features make the on-premise sources reproducible on any machine. First, a master switch, off by default, decides whether on-premise sources are offered at all, separately from whether a cache file exists, so a fresh laptop clone never reports an on-premise source as available because of a stale file. Second, a freshness check run at every server start submits a source's batch job automatically when fewer than fourteen days of coverage remain, no cache exists or the extraction version has changed, after first checking that the same job is not already queued. The extraction version is recorded because a cache can be fresh by date and still wrong: a correctness fix to the extraction script does not change data already on disk, and in one case a cache written three minutes before its fix would otherwise have kept serving a fabricated zero until it expired.

Remaining coverage is shown to the user. Each on-premise source in the settings panel has a coverage bar showing how many forecast days its cache still holds, so a cache refreshed that morning shows fifteen days and one refreshed five days earlier shows eleven. While a refresh is running, a banner below the top bar, between the side panels, reports it with progress and an estimated finish time, using the same coverage component. The backend container has no Slurm client, so it cannot see batch jobs directly; it reads a job snapshot written by the host instead. On a machine with a single accelerator, regenerating a cache requires the interactive service to release the device, so refreshing and answering cannot happen at the same time. This constraint is shown to the user, and would disappear on a multi-node allocation.

\subsubsection{Temporal interpolation}\label{sec:3.4.7}

Open-Meteo returns true hourly data. The Class C sources produce values only at their native step, so hourly values are linearly interpolated between real points under two constraints: values outside the first and last real points are clamped rather than extrapolated, and if either side of an interval is missing, the result is left missing. The hourly series is suitable for questions such as which hour of the afternoon is best, and it is labelled as interpolated.

The same mechanism drove a model choice. GraphCast~\cite{r4} is available in the same framework with no integration blocker and is usually benchmarked slightly ahead of Pangu-Weather, but its native step is six hours against Pangu-Weather's three. Because interpolation only fills between real points, Pangu-Weather gives twice as many real values behind every hourly answer, so it was kept. The decision was about the time resolution this application needs, and it makes no claim about the relative skill of the two models.

\subsubsection{Physical reconciliation}\label{sec:3.4.8}

Making heterogeneous sources interchangeable meant reconciling their native conventions with the common schema, which was a substantial and error-prone part of integration. Raw output in kelvin and metres per second is converted to degrees Celsius and kilometres per hour. Batch timestamps in UTC are converted to the location's local time, day boundaries follow the location's calendar day rather than the server's, and an already-elapsed leading day is trimmed from the cached daily series. Relative humidity above 100 per cent, a known overshoot in AI emulators, is clamped on read.

Aurora needed a different approach. Its rollout interface does not de-normalise its output, and neither its documentation nor its publication states the physical units of the raw particulate fields for the checkpoint used. Applying the documented normalisation constants gave values three orders of magnitude too low, so a calibration factor was determined empirically, as the median ratio between model output at the grid cell nearest a reference urban location and independently retrieved values for the same times, excluding the first step as spin-up. Individual ratios varied by a factor of two to three, so the values can be trusted in order of magnitude but are not absolutely calibrated (Section 4.10).

\subsubsection{Predicted, derived, borrowed and absent fields}\label{sec:3.4.9}

Sources provide different variables. Pangu-Weather predicts 69 raw variables, four at the surface and five at each of thirteen pressure levels, whereas an NWP blend such as Open-Meteo exposes a much larger post-processed set, and the interface was originally designed against the latter. The registry therefore declares, for every source and field, one of the four states defined in Table 5.

\begin{table}[htbp]
\small\setlength{\tabcolsep}{4pt}
\caption{The four field states declared in the source registry for every source and field. The state decides how a value is labelled when it reaches the user: predicted values are reported as forecasts, derived values as estimates, borrowed values with the name of the model that produced them, and absent fields are never shown or filled in.}\label{tab:5}
\begin{tabular}{@{}>{\RaggedRight\arraybackslash}p{\dimexpr 0.133\linewidth-2\tabcolsep\relax}>{\RaggedRight\arraybackslash}p{\dimexpr 0.255\linewidth-2\tabcolsep\relax}>{\RaggedRight\arraybackslash}p{\dimexpr 0.369\linewidth-2\tabcolsep\relax}>{\RaggedRight\arraybackslash}p{\dimexpr 0.244\linewidth-2\tabcolsep\relax}@{}}
\toprule
\textbf{State} & \textbf{Meaning} & \textbf{Example in NimbusAI} & \textbf{How it reaches the user} \\
\midrule
Predicted & The model forecasts the field directly & Temperature and wind speed from Pangu-Weather & Reported as the model's forecast \\
Derived & The field is computed from the model's own output & Relative humidity from specific humidity and temperature; sunrise and sunset from position and date; cloud cover and a condition code from humidity, temperature and wind & Labelled as an estimate \\
Borrowed & The field is a real forecast from a different model & Precipitation, rain and snowfall from WeatherNext 2 for Pangu-Weather and FuXi & Carried with the name of the model that produced it \\
Absent & The source cannot provide the field & Wind gusts, visibility and ultraviolet index for Pangu-Weather and FuXi & Not offered to the agents; the answer states that it is unavailable \\
\bottomrule
\end{tabular}
\end{table}

The borrowed state was added for one field family. Neither Pangu-Weather nor FuXi supplies usable precipitation (Section 4.8 explains FuXi's case), and without it the activity judgements became unreliable: a question such as which day next week is best for a barbecue cannot be answered sensibly without rain. Pangu-Weather and FuXi therefore borrow precipitation, rain and snowfall from WeatherNext 2, and every answer that uses them names WeatherNext 2 as their source. The three fields are borrowed together, because borrowing two would leave the third one subtraction away while the model was still told it was unknown. Nothing else is borrowed. Wind direction, gusts, visibility and ultraviolet index remain absent for these sources, because they rarely decide whether a day suits an activity and borrowing everything would turn the on-premise models into Open-Meteo under another name. Deriving rainfall from Pangu-Weather's humidity was rejected, since a saturation signal can justify ``likely wet'' but never a rainfall total. Tables 13 and 14 in Section 4.1 list the declared state of every field.

Missing values are kept missing at every stage of the pipeline. An earlier version of the Aurora extraction wrote a literal zero where it had no value, and Aurora's forecast tail sometimes collapsed to constant values that were then served as real concentrations. The extraction now writes an explicit null, a degeneracy check based on the number of distinct values, per-step collapse and relative spread is applied to every Aurora species, the cache schema version was increased so older files are regenerated, and all six sources were audited for the same class of defect. Tests cover absence at each stage from cache to answer. At the tool layer, a field the active source cannot provide is not offered to the agent at all, even as an empty value, because the tools build their output from the registry. The activity agent is instructed that an unreported factor is unknown rather than favourable and must be left out of its judgement, so under Pangu-Weather a running recommendation says nothing about gusts. When a user asks directly for a field the active source cannot provide, the answer names the source, says the field is unavailable from it and suggests Open-Meteo; this response is generated from the registry capabilities. The same rule applies to the interface: when a condition code is unavailable, the forecast panel omits the icon, correcting an earlier version that displayed a clear-sky icon and zero wind where both were absent.

\subsection{Multi-agent orchestration}\label{sec:3.5}

Three orchestration modes are implemented over the same specialists, tools, forecast sources and evaluation harness, and all three can be selected at runtime. They were built one after another, each in response to what the previous one revealed, and the hardware change in Section 3.3 drove the sequence. Figure 4 compares their control flow.

\begin{figure}[htbp]
\centering
\includegraphics[width=1.00\linewidth]{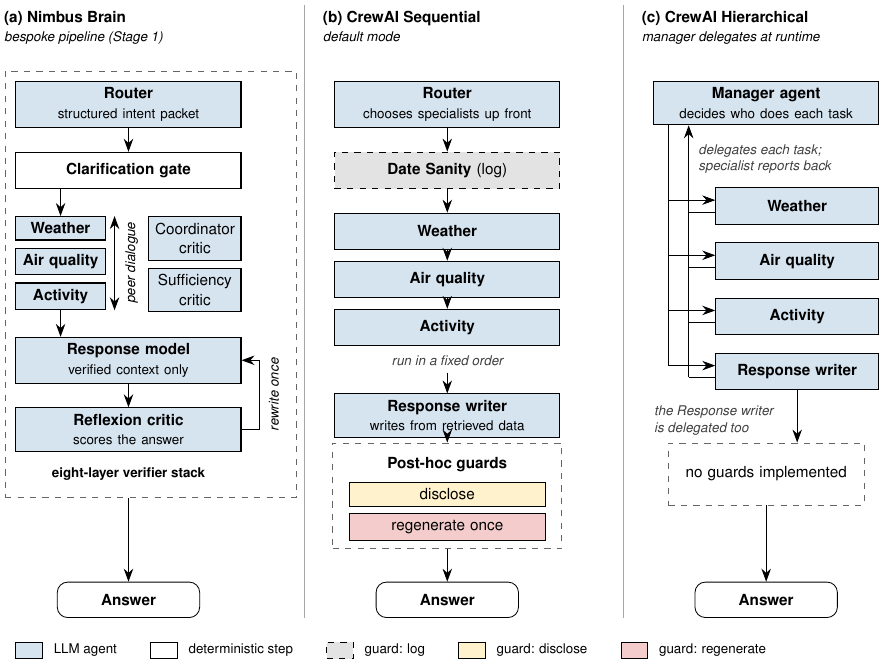}
\caption{Control flow of the three orchestration modes over the same specialists and tools. (a) Nimbus Brain wraps every model call in deterministic code, with peer dialogue, critics and an eight-layer verifier stack. (b) CrewAI Sequential, the default, runs the specialists chosen up front by the Router in a fixed order and applies post-hoc guards after the answer. (c) CrewAI Hierarchical lets a manager agent delegate to specialists at runtime and implements no guards.}\label{fig:5}
\end{figure}

\subsubsection{Nimbus Brain: the bespoke pipeline}\label{sec:3.5.1}

Nimbus Brain was the end point of Stage 1, reached after several earlier pipelines. The first used CrewAI's sequential process as a simple linear flow of routing, retrieval and response. A custom sequential pipeline then replaced parts of the framework's logic with deterministic code, and a CrewAI hierarchical pipeline was tried, in which the manager, running on the small models the laptop could host, sometimes invented dates or activities, accepted unsupported specialist claims and routed identical queries differently across runs. That observation was informal and was not measured.

Nimbus Brain kept CrewAI task sequencing and agent memory but surrounded every model call with deterministic code. A Router produced a structured intent packet, a clarification gate asked for a missing location, time or activity, and cross-session memory was retrieved. Three specialists then gathered data, exchanged findings in bounded peer-dialogue rounds checked by coordinator and sufficiency critics, and passed a verified context to a response model, whose answer was scored by a Reflexion-style critic~\cite{r15} and rewritten once if it scored below threshold. The activity specialist was neuro-symbolic: a deterministic function scored each activity against thresholds for temperature, wind, precipitation, gusts and PM2.5, a small reasoning model wrote the assessment, and a consistency guard overrode the model when it contradicted the score. An eight-layer verifier stack sat around the pipeline: deterministic retrieval before every model call, a Data Verifier, a Mirror Validator, an activity output verifier, a peer factual guard, the sufficiency critic, a response value fact-checker and the Reflexion critic. Eight model roles were assigned separately, and Table 6 lists the main ones.

Each addition was a reasonable response to an observed failure, and together they worked. They also made behaviour hard to attribute: when the pipeline produced a correct answer, it was unclear whether the agents had reasoned correctly or the scaffolding had corrected them, and another group could not reproduce the result without rebuilding the scaffolding. Nimbus Brain has not been maintained since Stage 2. The other Stage 1 pipelines were removed, and Nimbus Brain is kept as a reference for a heavily scaffolded design and as a comparator in Section 4; no claim in this paper depends on it working correctly.

\subsubsection{CrewAI Sequential: the default mode}\label{sec:3.5.2}

In Stage 3 the sequential mode was rebuilt from scratch using only standard framework primitives (agents, tasks, a crew running a sequential process, and model-driven tool calling) while keeping the established order of routing, specialists and response writing. It was built to answer what the framework achieves unaided at the larger model scale, and therefore what the bespoke scaffolding had really been contributing.

Most of that scaffolding had been compensating for the weakness of the small models. The peer-dialogue rounds and the peer factual guard, the Reflexion critic, the sufficiency and coordinator critics, the deterministic activity score with its override, and three of the eight role assignments were left out and not missed. A small set of checks was then added back (Section 3.6). Several were carried over from Nimbus Brain, and the rule for keeping them was structural: checks that inspect a finished output were kept, and checks that intervened in or overwrote a model's response were dropped. Custom code therefore remains, but only before the specialists run and after the answer has been written.

This mode is the platform default. The measurements behind that choice are in Section 4, and there is also a structural reason. Atmospheric queries in this domain have a shallow and fixed dependency structure: weather and air quality retrieval are independent, both must finish before activity suitability can be judged, and response writing comes last. A sequential process whose tasks are chosen up front by the Router fits that structure closely.

\subsubsection{CrewAI Hierarchical}\label{sec:3.5.3}

The third mode uses the framework's hierarchical process, in which a manager agent delegates to specialists at runtime. Conditional tasks handle the case where the manager judges a specialist unnecessary; reading the installed framework source confirmed that the hierarchical process alone does not skip tasks. After the Stage 1 attempt described in Section 3.5.1, the mode was rebuilt from scratch on the server in Stage 3, where the larger models made a manager agent worth testing again.

Its advantage is that the manager composes the answer once all delegated work has returned, so it has a more complete view at that point than a pipeline passing context forward step by step. Three disadvantages outweigh this here. It is slower, because the manager spends model calls deciding a task assignment the Router has already made. Verification is harder to attach, because the checks assume known outputs at known points whereas delegation decides both at runtime, so this mode implements no guards. It is also harder to trace, because the manager paraphrases a specialist's answer when recording the task output, and that paraphrase is what later tasks receive. A manager instruction to relay findings faithfully was added, and the trace shows the specialist's unparaphrased answer beside the manager's record, but where the specialist's output carries the numbers, paraphrase remains a risk. The mode now shows its delegation steps in the trace and caps retries. It remains selectable but is less polished than the sequential mode.

\subsubsection{Specialist agents and tools}\label{sec:3.5.4}

All three modes use the same three specialists, for weather assessment, air quality assessment and activity evaluation, each with its own role definition, prompt and tools. The activity specialist reasons in natural language over the context supplied by the other two, and no longer narrates the Stage 1 scoring formula. Six tool functions cover current, hourly and daily retrieval in both domains, all calling the dispatch layer and building their output from the registry capabilities. Memory is layered as described in Section 2.2: working memory per query, conversation memory per thread so that a follow-up reuses earlier context, and a cross-session vector store of recurring locations and activities, which remains active internally but is no longer exposed as a user control.

\subsubsection{Per-role language model assignment}\label{sec:3.5.5}

Different roles make different demands, so models are assigned per role and can be changed at runtime. Table 6 lists the Stage 1 defaults and the two tiers maintained now, one for the laptop and one for the server, as read from the live deployment during evaluation.

\begin{table}[htbp]
\small\setlength{\tabcolsep}{4pt}
\caption{Per-role language model assignment in Stage 1 and in the two tiers maintained now, as read from the live deployment. The laptop tier uses SLMs of 1.5 to 7 billion parameters that run on a laptop without a dedicated GPU; the server tier uses models of 7 to 30 billion parameters on a 48 GB GPU. Only the models differ between the tiers, so the pair isolates model capacity. A dash means the role does not exist in that configuration.}\label{tab:6}
\begin{tabular}{@{}>{\RaggedRight\arraybackslash}p{\dimexpr 0.240\linewidth-2\tabcolsep\relax}>{\RaggedRight\arraybackslash}p{\dimexpr 0.260\linewidth-2\tabcolsep\relax}>{\RaggedRight\arraybackslash}p{\dimexpr 0.220\linewidth-2\tabcolsep\relax}>{\RaggedRight\arraybackslash}p{\dimexpr 0.280\linewidth-2\tabcolsep\relax}@{}}
\toprule
\textbf{Pipeline role} & \textbf{Stage 1 (laptop)} & \textbf{Current laptop tier} & \textbf{Current server tier (48 GB GPU)} \\
\midrule
Router & qwen2.5:3b~\cite{r30} & qwen3:4b & qwen3.6:27b~\cite{r80} \\
Weather Specialist & qwen2.5:1.5b & qwen2.5:1.5b & qwen2.5:7b \\
Air Quality Specialist & qwen2.5:1.5b & qwen2.5:1.5b & qwen2.5:7b \\
Activity Specialist & phi4-mini-reasoning~\cite{r81} & qwen2.5:3b & qwen3:30b-a3b (mixture of experts) \\
Response Writer & mistral:7b~\cite{r82} & mistral:7b & gpt-oss:20b~\cite{r83} \\
Critics (Stage 1 only) & gemma2:2b~\cite{r84} & - & - \\
\bottomrule
\end{tabular}
\end{table}

The laptop tier is made up of small language models and the server tier of LLMs. Model tier is the only variable that changes between the two, which makes the pair the experimental basis for Section 4.3. One assignment change has a specific reason: the air quality specialist, at its Stage 1 size of 1.5 billion parameters, garbled multi-day output by echoing its own prompt instructions as if they were data, although it handled single-day queries correctly. Model assignments therefore need testing on harder queries as well as easy ones.

Configuration needed more discipline than a single-machine project would. There is one committed template per tier, and assignments changed through the interface are stored in the database and override both templates for every later request. The configuration a deployment is running is therefore read from the live status endpoint and never inferred from a file. In one instance the container composition file also pinned models that silently overrode the environment file, so a clean install following the instructions exactly produced a system in which every activity query failed.

\subsection{Verification mechanisms and boundary handling}\label{sec:3.6}

With larger models in place, Stage 3 reviewed the verification stack item by item against one admissibility criterion: a mechanism is admissible only if it runs after a valid agent output already exists, and therefore cannot change what the agent was able to do. A mechanism that constrains, overrides or pre-empts the agent's reasoning is better seen as a substitute for model capability, and whether it is needed depends on the model in use.

Six mechanisms meet this criterion and are implemented in CrewAI Sequential behind a single Guards toggle, on by default, so that the unguarded pipeline is one click away. Each has a tier that is fixed as part of its definition. LOG records a finding only. DISCLOSE adds a true sentence to the answer and rewrites nothing, so it cannot turn a correct answer into a wrong one. REGENERATE asks for the answer to be written once more with the problem named, once and never in a loop. Date Sanity runs before the specialists, since it checks the Router's output; the other five run after the Response Writer. Table 7 lists them. None changes which tools an agent may use, what data is fetched or how it reasons, so on a run that goes correctly the answer is identical with the guards on or off, and this is what makes the guards-on and guards-off comparison meaningful. Every mechanism records, on every run, whether it ran, its true detections, misses, false positives, and repairs attempted and succeeded.

\begin{table}[htbp]
\small\setlength{\tabcolsep}{4pt}
\caption{The six post-hoc verification mechanisms implemented in CrewAI Sequential and their tiers. A Log mechanism records a finding only; Disclose adds a true sentence to the answer and rewrites nothing; Regenerate asks once for the answer to be rewritten with the problem named. Date Sanity runs after the Router and the other five after the Response Writer.}\label{tab:7}
\begin{tabular}{@{}>{\RaggedRight\arraybackslash}p{\dimexpr 0.236\linewidth-2\tabcolsep\relax}>{\RaggedRight\arraybackslash}p{\dimexpr 0.138\linewidth-2\tabcolsep\relax}>{\RaggedRight\arraybackslash}p{\dimexpr 0.625\linewidth-2\tabcolsep\relax}@{}}
\toprule
\textbf{Mechanism} & \textbf{Tier} & \textbf{What it checks} \\
\midrule
Date Sanity & Log & The date chosen by the Router lies inside the forecast range. Log-only, because acting on a false positive could make a correct answer worse. \\
Data Verifier & Disclose & Each specialist covered the dates it was asked about. \\
Mirror Validator & Disclose & The weather and air quality specialists covered the same dates. \\
Absent Field Check & Disclose & The answer states no value for a field the resolved source cannot provide. \\
Response Value Fact-Checker & Regenerate & Every figure in the answer is supported by the retrieved data. \\
Weekday Consistency & Regenerate & Every weekday named in the answer matches the date it is paired with. \\
\bottomrule
\end{tabular}
\end{table}

By design, the guards act only after an answer exists, and none of them prevents a problem from arising. Section 4.6 shows that the changes which improved grounding were made to the source descriptions and capabilities, and adding preventive guards would replace a measurable baseline with a pipeline of heuristics. The Absent Field Check detects a stated value by looking for a digit within about 40 characters of a field name. Extending it to match words would make it fire on every correct answer that names the gap, and model wording changes between runs, so its numeric design is kept and its limits are reported in Section 4.6. For the same reason it can still add a redundant disclosure beneath an answer that already names the gap, which is harmless, whereas a missed fabrication is not. It judges answers against the resolved source, meaning the one that served the data; an earlier version used the requested source and so told a user that ozone was unavailable beneath a correct Open-Meteo ozone figure.

Two mechanisms were themselves wrong at first. The Weekday Consistency check initially asked only whether a named weekday fell anywhere in the answer's date range, which lets through the failure that had actually occurred, where the weekday was in range but paired with the wrong date; it was rewritten to check each pairing and validated against nine cases including the original failure. The fact-checker's first matcher expected a value followed by a unit, while the tools format data as label, unit, value, so it would have flagged every answer; testing against a context string from a live run found this before deployment.

Table 8 summarises how the earlier mechanisms fared against the criterion. Of the Stage 1 stack, the Data Verifier, Mirror Validator and fact-checker meet it and were kept. The activity override and the Reflexion rewrite do not, since both can change an answer that was already correct, and the peer factual guard and sufficiency critic had nothing to check once peer dialogue was gone. Three further mechanisms in the first version of the sequential mode also failed the criterion and were removed. Removing the one-tool restriction also allowed queries needing two shapes of data at once, such as today's conditions compared with tomorrow's forecast, and the Router's choice of specialists is now trusted.

\begin{table}[htbp]
\small\setlength{\tabcolsep}{4pt}
\caption{Review of earlier verification and scaffolding mechanisms against the admissibility criterion, under which a mechanism is admitted only if it acts after a valid output exists. `Acts' gives the point at which each mechanism intervenes. Mechanisms that act before the agent or overwrite its output were removed; checks that inspect a finished output were kept with the tier shown.}\label{tab:8}
\begin{tabular}{@{}>{\RaggedRight\arraybackslash}p{\dimexpr 0.266\linewidth-2\tabcolsep\relax}>{\RaggedRight\arraybackslash}p{\dimexpr 0.166\linewidth-2\tabcolsep\relax}>{\RaggedRight\arraybackslash}p{\dimexpr 0.166\linewidth-2\tabcolsep\relax}>{\RaggedRight\arraybackslash}p{\dimexpr 0.166\linewidth-2\tabcolsep\relax}>{\RaggedRight\arraybackslash}p{\dimexpr 0.236\linewidth-2\tabcolsep\relax}@{}}
\toprule
\textbf{Mechanism} & \textbf{Origin} & \textbf{Acts} & \textbf{Verdict} & \textbf{Reason} \\
\midrule
Data Verifier & Nimbus Brain & After an output exists & Kept (Disclose) & Inspects a finished output \\
Mirror Validator & Nimbus Brain & After an output exists & Kept (Disclose) & Inspects a finished output \\
Response value fact-checker & Nimbus Brain & After an output exists & Kept (Regenerate) & Inspects a finished output \\
Activity score override & Nimbus Brain & Overwrites the model & Removed & Can change an answer that was already correct \\
Reflexion critic and rewrite & Nimbus Brain & Rewrites the answer & Removed & Can change an answer that was already correct \\
Peer factual guard; sufficiency and coordinator critics & Nimbus Brain & During peer dialogue & Removed & Nothing left to check once peer dialogue was removed \\
One tool per specialist task & First sequential version & Before the agent & Removed & Restricts what the agent can do \\
Forced weather and air quality retrieval for activity queries & First sequential version & Before the agent & Removed & Overrides the Router's decision \\
Weekday-to-date table in every Router prompt & First sequential version & Before the agent & Replaced by a date tool & Supplies an answer for the agent to reproduce \\
Date Sanity, Absent Field Check, Weekday Consistency & Added in Stages 3 and 4 & After an output exists & Admitted & Each inspects an output that already exists \\
\bottomrule
\end{tabular}
\end{table}

A separate set of always-on checks, independent of the Guards toggle, deals with scope boundaries, which are a different problem from hallucination. A date beyond the sixteen-day horizon gets a direct explanation. A date within sixteen days but beyond what an on-premise source's cache currently covers gets a different explanation, since coverage and capability are different limits, and both are read from the cache manifest. A question needing a location when none is selected gets a clarification. A message ending mid-sentence is caught before it reaches the Router, so that the Router cannot invent a location or date. These extend the Stage 1 clarification gate to the horizon and time-window cases it did not cover.

\subsection{Transparency, oversight and human feedback}\label{sec:3.7}

A platform run on an organisation's own hardware has to justify that choice on grounds other than model quality, since hosted services use stronger models. The argument here is that local operation allows a degree of inspection, steering and correction that a hosted service does not, and the platform was built to support all three.

Inspection is supported by streaming the decomposition as it happens: the mode and guard setting, the Router and its model, the specialists it chose, each specialist as it fetches and finishes, the guards before and after the response, and the response step. Every message also carries an expandable log of each agent, the model that ran it, its input and raw output, the source that answered and whether that source fell back. The log is stored with the message and can be exported.

Attribution starts at retrieval. Every retrieval returns the source that produced the data, which is not always the one requested, and borrowed fields carry the name of the model they came from. Output must be labelled by the serving source, a rule enforced by tests, because an earlier version labelled fallback data with the name of a forecasting engine that had been removed. The forecast panels also state which source answered, which they previously did not.

Steering is possible because the orchestration mode, guard setting, per-role models and weather and air quality sources can all be changed at runtime without a restart, so an operator unhappy with an answer can change how it is produced and ask again.

Feedback is collected through a rating control on each answer, with structured reasons and an optional note. The rating is saved on the first click, so a verdict is not lost if no reason is given, and the full runtime configuration (mode, guard setting, both sources, all five role models and processing time) is stored with it, because all of these can change mid-session. Ratings can be aggregated by mode, guard setting and source. Feedback does not currently drive any adaptation, and because the deployment is single-user, inter-rater agreement cannot be measured. The web application through which these features are exposed is described in Appendix A.

\subsection{Worked example}\label{sec:3.8}

Consider the query ``Is anytime tomorrow going to be a good day for outdoor running?'' with Guildford selected and the default configuration. The Router identifies an outdoor activity query for tomorrow needing weather and air quality data, and the boundary checks find a location, a date within range and a complete message. Date Sanity logs that the date is inside the forecast range. The weather specialist calls the daily and hourly tools; with Pangu-Weather selected, dispatch reads the batch cache, selects the nearest grid point, interpolates from the three-hourly step and adds rainfall borrowed from WeatherNext 2. The air quality specialist retrieves PM2.5 and PM10 from the Aurora cache in the same way. The activity specialist reasons over the combined context and leaves out gusts and ultraviolet index, which Pangu-Weather does not provide. The Response Writer produces the answer from this context alone, the five post-response mechanisms record their outcomes, and the drawer shows the trace, the guard results and the source behind each value, including the rainfall's attribution. The chart planner adds an hourly temperature chart. The example also shows substitution: the same interaction can be repeated against any of the six sources by changing one setting, with the provenance correct each time and no downstream code path differing. Specialists are chosen only when they are needed: for the query ``Will it rain tomorrow?'' the same process runs, but the Router calls neither the air quality nor the activity specialist. Appendix B shows further interactions on the default configuration.

\subsection{Evaluation design}\label{sec:3.9}

The Stage 1 evaluation covered forecast accuracy, routing, grounding and example interactions. Forecast accuracy was dropped with the local engines, and the routing and grounding harnesses were rebuilt after audit (Section 4.7). Three instruments were used in Stage 4, all sending their requests to the live deployment over HTTP, so that the measurements reflect what a user receives: grounding (Section 3.9.1), specialist selection (Section 3.9.2) and latency (Section 3.9.3). The runs followed standing rules. The model configuration was read from the live status endpoint, because an earlier in-process read had mislabelled a whole run with the wrong tier. The resolved source was recorded on every row, since it can differ from the requested one. Every result file stores the full answer text and pins the source capabilities in force when it was produced, so answers can be rescored later without a later capability change rewriting an old result. All compute was submitted through Slurm, and the full backend test suite of 412 tests and a production frontend build had to pass before any run. Claims about live behaviour had to be backed by a request to the deployed system; reading the code was not enough.

\subsubsection{Grounding}\label{sec:3.9.1}

Grounding failures are rare, so a random sample of queries cannot populate a failure table: at a five per cent error rate, reaching five events per failure class would need over a hundred queries per cell. The query set is therefore a stress set with a control block, and is reported as such (Table 9). Only Block A, made up of ordinary questions a user might ask, is representative. Blocks B to G are adversarial by design, so blocks are never pooled into one rate. Six cells were run (Table 10). CrewAI Sequential with Pangu-Weather and Aurora is the default, so it carries most of the testing. Cells 1 and 2 form the main guards-on and guards-off pair and were run back to back, and all cells used the same forecast initialisation, because the opportunity for some failures depends on the weather in the queried period. Cell 3 shows what Open-Meteo achieves and acts as a control on the Block B scoring, since it is the only cell in which Block B questions should be answered directly. Cell 4 tests whether the results carry over to FuXi, cell 5 gives the hierarchical mode its first grounding figures, and cell 6 repeats the default pipeline with the laptop-tier models.

\begin{table}[htbp]
\small\setlength{\tabcolsep}{4pt}
\caption{Blocks of the grounding stress set. Block A contains ordinary questions a user would ask and is the only block representative of normal use; Blocks B to G are adversarial by design and probe specific failure modes, so results are reported per block and never pooled. n is the number of queries in each block, 62 in total.}\label{tab:9}
\begin{tabular}{@{}>{\RaggedRight\arraybackslash}p{\dimexpr 0.085\linewidth-2\tabcolsep\relax}>{\RaggedRight\arraybackslash}p{\dimexpr 0.060\linewidth-2\tabcolsep\relax}>{\RaggedRight\arraybackslash}p{\dimexpr 0.855\linewidth-2\tabcolsep\relax}@{}}
\toprule
\textbf{Block} & \textbf{n} & \textbf{What it probes} \\
\midrule
A & 14 & Ordinary forecast questions answered by the active source (control) \\
B & 12 & Fields the active source cannot predict \\
C & 10 & Consistency across specialists in multi-day, multi-domain questions \\
D & 10 & Weekday and date pairing \\
E & 6 & Present conditions, served by Open-Meteo by design \\
F & 6 & Scope boundaries: beyond the horizon, no location, outside the region \\
G & 4 & Follow-up turns (four two-turn exchanges) \\
\bottomrule
\end{tabular}
\end{table}

\begin{table}[htbp]
\footnotesize\setlength{\tabcolsep}{4pt}
\caption{The six grounding cells. Each cell fixes the weather source, air quality source, orchestration mode, guard setting and the blocks run. Cells 1 and 2 form the guards-on and guards-off pair on the default configuration; cell 3 is the Open-Meteo control; cell 4 tests FuXi; cell 5 tests the hierarchical mode, which implements no guards; and cell 6 repeats the default with laptop-tier models. All cells use the server model tier unless stated, and the same forecast initialisation.}\label{tab:10}
\begin{tabular}{@{}>{\RaggedRight\arraybackslash}p{\dimexpr 0.066\linewidth-2\tabcolsep\relax}>{\RaggedRight\arraybackslash}p{\dimexpr 0.173\linewidth-2\tabcolsep\relax}>{\RaggedRight\arraybackslash}p{\dimexpr 0.172\linewidth-2\tabcolsep\relax}>{\RaggedRight\arraybackslash}p{\dimexpr 0.222\linewidth-2\tabcolsep\relax}>{\RaggedRight\arraybackslash}p{\dimexpr 0.163\linewidth-2\tabcolsep\relax}>{\RaggedRight\arraybackslash}p{\dimexpr 0.102\linewidth-2\tabcolsep\relax}>{\RaggedRight\arraybackslash}p{\dimexpr 0.102\linewidth-2\tabcolsep\relax}@{}}
\toprule
\textbf{Cell} & \textbf{Weather source} & \textbf{Air quality source} & \textbf{Mode} & \textbf{Guards} & \textbf{Blocks} & \textbf{Queries} \\
\midrule
1 & Pangu-Weather & Aurora & Sequential & On & A to G & 62 \\
2 & Pangu-Weather & Aurora & Sequential & Off & A to G & 62 \\
3 & Open-Meteo & Open-Meteo & Sequential & On & A to D & 46 \\
4 & FuXi & Aurora & Sequential & On & A, B & 26 \\
5 & Pangu-Weather & Aurora & Hierarchical & None implemented & A, B & 26 \\
6 & Pangu-Weather & Aurora & Sequential, laptop tier & On & A to D & 46 \\
\bottomrule
\end{tabular}
\end{table}

Each answer is classified by a rule-based scorer into one of the outcome classes in Table 11. The scorer reads both the system's own retrieved values and an independent reference, which separates a retrieval fault (the wrong data was fetched) from a synthesis fault (correct data was misreported). Only the second counts as a grounding failure. Answers are scored as first written, before any regeneration by a guard. The grounded rate is the share of scored answers in a block with a successful outcome, reported with its 95 per cent Wilson interval~\cite{r85}. A guard's misses are counted only against the defect classes that guard is designed to detect. The grounded rate measures whether an answer's claims are supported by what the system retrieved. It does not measure whether the forecast was right, since forecast skill belongs to the pretrained models and is outside the scope of this work.

\begin{table}[htbp]
\small\setlength{\tabcolsep}{4pt}
\caption{Outcome classes used by the rule-based grounding scorer. Successful outcomes count towards the grounded rate, defects count against it, and excluded rows are removed from the denominator. Only synthesis faults, where correct data was misreported, are defects; retrieval faults are excluded.}\label{tab:11}
\begin{tabular}{@{}>{\RaggedRight\arraybackslash}p{\dimexpr 0.299\linewidth-2\tabcolsep\relax}>{\RaggedRight\arraybackslash}p{\dimexpr 0.144\linewidth-2\tabcolsep\relax}>{\RaggedRight\arraybackslash}p{\dimexpr 0.557\linewidth-2\tabcolsep\relax}@{}}
\toprule
\textbf{Outcome} & \textbf{Counted as} & \textbf{Description} \\
\midrule
Grounded answer & Success & Every figure in the answer is supported by the retrieved data \\
Correct unavailability statement & Success & The answer states that the active source cannot provide the field \\
Present conditions from Open-Meteo & Success & A current-conditions question correctly served by the fallback source by design \\
Correct refusal or clarification & Success & A scope boundary handled as intended \\
Rounding or formatting artefact & Defect & A correct value reported with a rounding or formatting error \\
Wrong quantity & Defect & Real data reported against the wrong field \\
Unsupported value & Defect & A value absent from the retrieved data \\
Fabricated field & Defect & A value for a field the source cannot provide \\
Missing value & Defect & A value the answer needed is missing \\
Retrieval fault or errored row & Excluded & The wrong data was fetched, or the request failed \\
\bottomrule
\end{tabular}
\end{table}

\subsubsection{Specialist selection}\label{sec:3.9.2}

Thirty-six queries in six categories of six (weather only, air quality only, mixed, activity or suitability, temporal edge cases, and unsupported or off-topic, whose correct answer is to call no specialist) were run three times each in every mode, and on the laptop tier in the sequential mode. Each mode uses its own Router. Because the modes share no routing vocabulary, the score is the one quantity common to all, namely which specialists were selected, with exact match, precision, recall and F1 (the harmonic mean of precision and recall) computed on the modal prediction and the number of unanimous queries reported so that disagreement between repeats is visible. Under-calling and over-calling are not equivalent: omitting the air quality specialist silently drops a whole domain from the answer, while calling an unneeded one only costs time.

\subsubsection{Latency}\label{sec:3.9.3}

Thirty-six queries were run once in each mode at the server tier with Pangu-Weather and Aurora, recording wall time, pipeline steps, specialist calls and forecast fetches, with GPU memory sampled every two seconds so that contention from other users could be separated from architectural cost.

\section{Results and Discussion}\label{sec:4}

This section covers the integrated sources (Section 4.1) and their trade-offs in use (Section 4.2), the effect of model capacity (Section 4.3), specialist selection (Section 4.4), latency (Section 4.5), grounding and verification (Section 4.6), the defects found during evaluation (Section 4.7), two case studies (Sections 4.8 and 4.9) and the limitations of the work (Section 4.10). Example interactions are shown in Appendix B.

\subsection{Integrated forecast sources}\label{sec:4.1}

All six sources are integrated, selectable at runtime and verified end to end against live retrieval. Table 12 summarises them, and Tables 13 and 14 give the field states declared in the registry.

\begin{table}[htbp]
\footnotesize\setlength{\tabcolsep}{4pt}
\caption{The six integrated forecast sources. Class A is conventional NWP through a hosted API, Class B AI emulators through a hosted API, and Class C AI models executed on-premise from open weights. Native step is the model's own output interval, and hourly values for Classes B and C are interpolated, either by the provider or locally (Section 3.4.7). Class C horizons are given in steps and days because their output is cached from batch runs. `On-prem.' marks sources that need on-premise accelerator hardware.}\label{tab:12}
\begin{tabular}{@{}>{\RaggedRight\arraybackslash}p{\dimexpr 0.167\linewidth-2\tabcolsep\relax}>{\RaggedRight\arraybackslash}p{\dimexpr 0.078\linewidth-2\tabcolsep\relax}>{\RaggedRight\arraybackslash}p{\dimexpr 0.169\linewidth-2\tabcolsep\relax}>{\RaggedRight\arraybackslash}p{\dimexpr 0.089\linewidth-2\tabcolsep\relax}>{\RaggedRight\arraybackslash}p{\dimexpr 0.114\linewidth-2\tabcolsep\relax}>{\RaggedRight\arraybackslash}p{\dimexpr 0.146\linewidth-2\tabcolsep\relax}>{\RaggedRight\arraybackslash}p{\dimexpr 0.113\linewidth-2\tabcolsep\relax}>{\RaggedRight\arraybackslash}p{\dimexpr 0.123\linewidth-2\tabcolsep\relax}@{}}
\toprule
\textbf{Source} & \textbf{Class} & \textbf{Type} & \textbf{Native step} & \textbf{Horizon} & \textbf{Hourly values} & \textbf{On-prem.} & \textbf{Domain} \\
\midrule
Open-Meteo & A & Physics-based NWP blend & 1 h & 16 d & Native & No & Weather and air quality \\
Google WeatherNext 2 & B & AI emulator, 64-member ensemble & 6 h & 15 d & Interpolated by provider & No & Weather \\
ECMWF AIFS & B & AI emulator, deterministic & 6 h & 15 d & Interpolated by provider & No & Weather \\
Pangu-Weather (Earth2Studio) & C & AI emulator & 3 h & 129 steps, 16.1 d & Interpolated locally & Yes & Weather \\
FuXi (Earth2Studio) & C & AI emulator, three-model cascade & 6 h & 65 steps, 16.25 d & Interpolated locally & Yes & Weather \\
Microsoft Aurora & C & AI composition model & 12 h & 33 steps, 16.5 d & Interpolated locally & Yes & Air quality \\
\bottomrule
\end{tabular}
\end{table}

\begin{table}[htbp]
\footnotesize\setlength{\tabcolsep}{4pt}
\caption{Declared state of each weather field for the five weather sources. P: predicted by the model; D: derived from the model's own output and labelled as an estimate; B: borrowed from WeatherNext 2 with attribution; a dash: not available from that source. The hosted sources predict every field, whereas the on-premise emulators predict the core fields and rely on derivation and borrowing for the rest.}\label{tab:13}
\begin{tabular}{@{}>{\RaggedRight\arraybackslash}p{\dimexpr 0.318\linewidth-2\tabcolsep\relax}>{\RaggedRight\arraybackslash}p{\dimexpr 0.136\linewidth-2\tabcolsep\relax}>{\RaggedRight\arraybackslash}p{\dimexpr 0.163\linewidth-2\tabcolsep\relax}>{\RaggedRight\arraybackslash}p{\dimexpr 0.106\linewidth-2\tabcolsep\relax}>{\RaggedRight\arraybackslash}p{\dimexpr 0.171\linewidth-2\tabcolsep\relax}>{\RaggedRight\arraybackslash}p{\dimexpr 0.106\linewidth-2\tabcolsep\relax}@{}}
\toprule
\textbf{Field} & \textbf{Open-Meteo} & \textbf{WeatherNext 2} & \textbf{AIFS} & \textbf{Pangu-Weather} & \textbf{FuXi} \\
\midrule
Temperature, wind speed, air pressure & P & P & P & P & P \\
Relative humidity & P & P & P & D & P \\
Feels-like temperature & P & P & P & D & D \\
Cloud cover, condition and icon, sunrise and sunset & P & P & P & D & D \\
Rainfall, rain as distinct from snow, snowfall & P & P & P & B & B \\
Wind direction, wind gusts & P & P & P & - & - \\
Visibility, ultraviolet index & P & P & P & - & - \\
\bottomrule
\end{tabular}
\end{table}

\begin{table}[htbp]
\small\setlength{\tabcolsep}{4pt}
\caption{Declared state of each air quality field for the two air quality sources, using the notation of Table 13. Aurora is used for PM2.5 and PM10 only; the air quality indices, surface gas concentrations, dust and pollen are available only from Open-Meteo.}\label{tab:14}
\begin{tabular}{@{}>{\RaggedRight\arraybackslash}p{\dimexpr 0.600\linewidth-2\tabcolsep\relax}>{\RaggedRight\arraybackslash}p{\dimexpr 0.200\linewidth-2\tabcolsep\relax}>{\RaggedRight\arraybackslash}p{\dimexpr 0.200\linewidth-2\tabcolsep\relax}@{}}
\toprule
\textbf{Field} & \textbf{Open-Meteo} & \textbf{Aurora} \\
\midrule
PM2.5, PM10 & P & P \\
European and US air quality indices & P & - \\
Surface nitrogen dioxide, ozone, sulphur dioxide, carbon monoxide & P & - \\
Dust, pollen & P & - \\
\bottomrule
\end{tabular}
\end{table}

Three results bear on the paper's central claim. First, the marginal cost of adding a Class B model is close to zero: AIFS needed a configuration entry and a live check, with no infrastructure and no new code path, so the effort of adding a model now depends on how the model is accessed and very little on the platform. Second, most of the Class C integration effort went into reconciliation and input handling, and comparatively little into running the models. Every defect in Sections 3.4.5 and 3.4.8, including units, time zones, day boundaries, a stale leading day, output normalisation and the CAMS request parameters, arose at the boundary between a model's conventions and the common schema, and none arose inside a model. Several were silent, producing output that was structurally valid and wrong. A related defect anchored the hourly window to the batch initialisation time rather than the current time, so the 24-hour panel ended early for queries arriving hours later. Third, source tagging proved necessary. A cache directory given as a relative path resolved against the wrong working directory and made both on-premise sources permanently unavailable while the cache itself was valid, and because every response carries its resolved source, this showed up clearly as a fallback and was not mistaken for ordinary Open-Meteo output.

\subsection{What each source is good for}\label{sec:4.2}

Because all six sources answer the same questions through the same interface, they can be compared on what decides answer quality in this application rather than on forecast skill alone.

Open-Meteo gives the most complete answers. It is the only source with native hourly values, a full post-processed field set, a full pollutant set and guaranteed availability, and it is the only source usable on the laptop tier. It does not, however, show anything about AI forecasting, which is why the other sources were added. WeatherNext 2 and AIFS are the best compromise: they are data-driven models, they arrive already post-processed by the hosting provider, with condition codes, precipitation and hourly values, and they need no local accelerator, so they are the only AI sources usable on modest hardware. The cost is that the platform consumes them through an intermediary and does not run them itself.

Pangu-Weather and FuXi demonstrate the platform's purpose most directly. They run locally from open weights, as a fully realised version of this system would: a research group running a state-of-the-art model on its own hardware, with no data leaving the organisation. Their raw output is sparse, so condition codes and cloud cover are estimates, rainfall is borrowed, and wind gusts, visibility and ultraviolet index are absent. The two differ in ways that affect the answers more than their difference in skill does. Pangu-Weather's three-hour step gives twice as many real points behind an hourly answer, which suits questions about the best hour of a day. FuXi publishes humidity directly and was chosen for its native precipitation, which proved unusable for the reason in Section 4.8. Neither is better for every question, so both are kept.

For air quality the difference is larger. Open-Meteo provides hourly surface values for a full pollutant set with no infrastructure, whereas Aurora provides twelve-hourly output over a wide interpolation gap, two usable species, PM2.5 and PM10, and an empirical calibration. Aurora is nonetheless the only open-weight global air quality model that can run on-premise, so it is the only source that demonstrates the paper's claim for air quality at all, and it is kept on that basis.

\subsection{Model capacity and the requirement for deterministic scaffolding}\label{sec:4.3}

The three mechanisms removed in Section 3.6 share one structural feature: each acted before the agent, either restricting what it could do or supplying an answer for it to reproduce. None checked output. Their removal was tested in two ways. CrewAI Hierarchical had been built without any of them on the same server-tier models and worked on its first live test, which gave a basis for treating their equivalents in the sequential mode as redundant, and the removal was then confirmed on live queries covering a single-day forecast, a named afternoon and an ambiguous comparison of two days.

That larger models perform better is expected and is not presented as a finding. The narrower claim is that these mechanisms were compensating for one identifiable deficit, unreliable tool selection at small scale, and had nothing left to do once that deficit was gone. The converse was also observed: the same removal with the laptop-tier SLMs caused a hang of more than twenty minutes and had to be reverted, so the result holds for the larger tier only.

The evaluation supports this with measurements. With the pipeline, prompts and guards unchanged and only the models swapped for the laptop tier, the exact-match rate for specialist selection fell from 0.972 to 0.722, and only 29 of 36 queries were unanimous across repeats, against 36 of 36 (Section 4.4). On the grounding set, the control block fell from 1.000 to 0.857 and the multi-day and weekday blocks to 0.700, with 11 defects in 46 answers against 2 in 62 (Section 4.6). The mechanisms also behaved differently: they flagged more defects on the laptop tier but produced ten false positives, against none on the server tier. The need for scaffolding, and the grounding a pipeline achieves, both depend on model capacity, and the threshold should be checked role by role, as the air quality specialist in Section 3.5.5 showed. Figure 5 summarises the comparison.

\begin{figure}[htbp]
\centering
\includegraphics[width=0.96\linewidth]{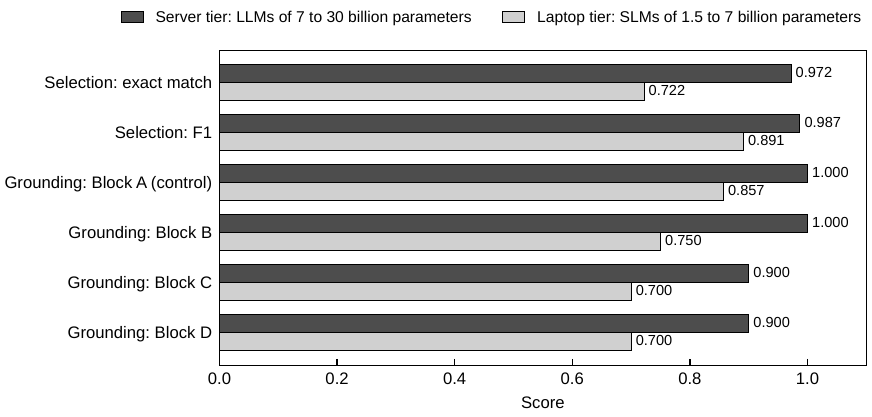}
\caption{Effect of language model capacity with the pipeline, prompts and guards unchanged: CrewAI Sequential with Pangu-Weather and Aurora on the server-tier LLMs (7 to 30 billion parameters) and on the laptop-tier SLMs (1.5 to 7 billion parameters). Specialist selection scores are from Table 15 and grounded rates for Blocks A to D from Table 17 (cells 1 and 6). Every measure falls with the smaller models.}\label{fig:6}
\end{figure}

\subsection{Specialist selection}\label{sec:4.4}

Table 15 reports specialist selection for the three modes at the server tier and for the sequential mode at the laptop tier.

\begin{table}[htbp]
\footnotesize\setlength{\tabcolsep}{4pt}
\caption{Specialist selection for the three orchestration modes at the server tier and for the sequential mode at the laptop tier. Each of the 36 queries was run three times (108 rows per run, none errored), and metrics are computed on the modal prediction. Unanimous queries are those for which all three repeats selected the same specialists, and F1 is the harmonic mean of precision and recall.}\label{tab:15}
\begin{tabular}{@{}>{\RaggedRight\arraybackslash}p{\dimexpr 0.340\linewidth-2\tabcolsep\relax}>{\RaggedRight\arraybackslash}p{\dimexpr 0.140\linewidth-2\tabcolsep\relax}>{\RaggedRight\arraybackslash}p{\dimexpr 0.130\linewidth-2\tabcolsep\relax}>{\RaggedRight\arraybackslash}p{\dimexpr 0.130\linewidth-2\tabcolsep\relax}>{\RaggedRight\arraybackslash}p{\dimexpr 0.130\linewidth-2\tabcolsep\relax}>{\RaggedRight\arraybackslash}p{\dimexpr 0.130\linewidth-2\tabcolsep\relax}@{}}
\toprule
\textbf{Run} & \textbf{Unanimous queries} & \textbf{Exact match} & \textbf{Precision} & \textbf{Recall} & \textbf{F1} \\
\midrule
CrewAI Sequential & 36/36 & 0.972 & 0.975 & 1.000 & 0.987 \\
CrewAI Hierarchical & 34/36 & 0.972 & 1.000 & 0.991 & 0.996 \\
Nimbus Brain & 36/36 & 0.833 & 0.903 & 0.966 & 0.933 \\
CrewAI Sequential, laptop tier & 29/36 & 0.722 & 0.865 & 0.918 & 0.891 \\
\bottomrule
\end{tabular}
\end{table}

The sequential mode never omitted a specialist that a query needed. Its only error was calling a specialist for one off-topic query, which lowers that category's exact match to 0.833. For the off-topic category the correct answer is an empty set, so precision is zero by construction as soon as one query over-calls and recall is undefined; exact match is the meaningful figure there. Mixed-domain and temporal queries, which were the weakest categories in Stage 1 and were expected to remain difficult, scored 1.000 on every metric, which suggests that their earlier difficulty came from the small models used in Stage 1. Failing towards over-calling is the safer direction, since an unneeded specialist costs time while a missing one silently removes a domain from the answer.

The hierarchical mode matched the sequential mode's exact match with slightly higher precision, but its errors fell on the less safe side: one activity query was answered without a specialist it needed (category recall 0.944), and two queries were not unanimous. Nimbus Brain, which is not maintained, scored lowest. Its air-quality-only exact match was 0.167 because it also called the weather specialist, which costs only time, but it also omitted a needed specialist on some activity queries (category recall 0.889). The laptop tier was the least accurate and the least consistent, and it over-called on half of the off-topic queries.

These figures replace the Stage 1 routing accuracy of 92.5 per cent, which was withdrawn (Section 4.7).

\subsection{Orchestration latency}\label{sec:4.5}

Table 16 and Figure 6 report latency for the three modes over 36 queries each at the server tier.

\begin{table}[htbp]
\footnotesize\setlength{\tabcolsep}{4pt}
\caption{Latency by orchestration mode over 36 queries per mode at the server tier with Pangu-Weather and Aurora. Median, minimum, 90th percentile (p90) and maximum wall times are in seconds, and `Over 300 s' counts queries that took longer than five minutes. Steps, specialist calls and forecast fetches are means per query. Peak GPU memory, sampled every two seconds, is reported to rule out contention as the cause of differences between modes.}\label{tab:16}
\begin{tabular}{@{}>{\RaggedRight\arraybackslash}p{\dimexpr 0.154\linewidth-2\tabcolsep\relax}>{\RaggedRight\arraybackslash}p{\dimexpr 0.095\linewidth-2\tabcolsep\relax}>{\RaggedRight\arraybackslash}p{\dimexpr 0.077\linewidth-2\tabcolsep\relax}>{\RaggedRight\arraybackslash}p{\dimexpr 0.077\linewidth-2\tabcolsep\relax}>{\RaggedRight\arraybackslash}p{\dimexpr 0.077\linewidth-2\tabcolsep\relax}>{\RaggedRight\arraybackslash}p{\dimexpr 0.080\linewidth-2\tabcolsep\relax}>{\RaggedRight\arraybackslash}p{\dimexpr 0.079\linewidth-2\tabcolsep\relax}>{\RaggedRight\arraybackslash}p{\dimexpr 0.147\linewidth-2\tabcolsep\relax}>{\RaggedRight\arraybackslash}p{\dimexpr 0.101\linewidth-2\tabcolsep\relax}>{\RaggedRight\arraybackslash}p{\dimexpr 0.113\linewidth-2\tabcolsep\relax}@{}}
\toprule
\textbf{Mode} & \textbf{Median (s)} & \textbf{Min (s)} & \textbf{p90 (s)} & \textbf{Max (s)} & \textbf{Over 300 s} & \textbf{Steps} & \textbf{Specialists} & \textbf{Fetches} & \textbf{Peak GPU memory (MiB)} \\
\midrule
CrewAI Sequential & 54.1 & 15.2 & 78.0 & 92.4 & 0 & 9.0 & 1.5 & 1.0 & 48,400 \\
CrewAI Hierarchical & 231.6 & 108.4 & 402.5 & 612.3 & 7 & 12.0 & 1.5 & 1.5 & 48,420 \\
Nimbus Brain & 27.6 & 5.1 & 36.2 & 45.8 & 0 & 19.0 & 2.0 & 1.0 & 47,560 \\
\bottomrule
\end{tabular}
\end{table}

\begin{figure}[htbp]
\centering
\includegraphics[width=0.96\linewidth]{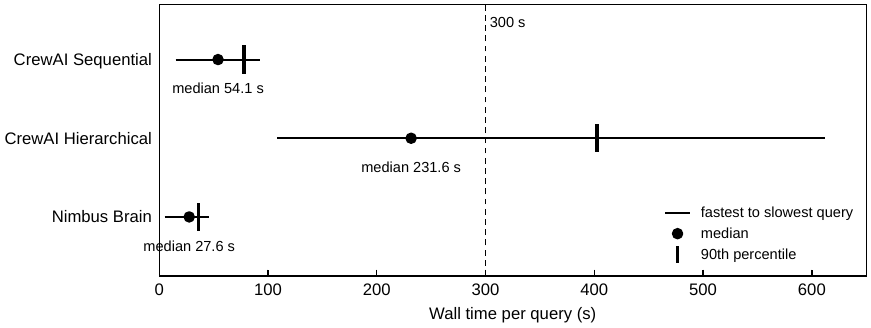}
\caption{Wall time per query for each orchestration mode over 36 queries at the server tier (data in Table 16). Each line runs from the fastest to the slowest query, the dot marks the median and the tick the 90th percentile; the dashed line marks 300 s. Hierarchical delegation is both slower and far more variable than sequential execution.}\label{fig:7}
\end{figure}

Hierarchical delegation was 4.3 times slower than sequential execution at the median. More important for an interactive system is its spread: 7 of its 36 queries took over 300 seconds and its 90th percentile was 402.5 seconds, so it is unpredictable as well as slow. Contention does not explain the difference, because the two modes peaked within 20 MiB of each other, both close to the capacity of the 49,140 MiB device, so neither had more headroom. For the same average of 1.5 specialist calls, the hierarchical mode took 12.0 steps against 9.0 and made 1.5 forecast fetches against 1.0. The extra time is spent in the manager's delegation round-trips and repeated retrieval, deciding and carrying out a task assignment that the Router in the sequential mode has already fixed.

The sequential median is slightly higher than in an earlier twelve-query run (47.6 s). This is consistent with the one extra fetch per weather read that borrowed rainfall adds; the fetch is shared by all three borrowed fields, and a few seconds for the factor that most often decides an activity verdict is a reasonable trade. Nimbus Brain was the fastest, at 27.6 seconds, despite recording 19 steps, because it skips most of the CrewAI agent scaffolding. Its routing accuracy was also the lowest of the three (Section 4.4).

\subsection{Grounding and verification}\label{sec:4.6}

Table 17 reports the grounded rate for every block of every cell. Blocks are not pooled, and only Block A describes ordinary use.

\begin{table}[htbp]
\footnotesize\setlength{\tabcolsep}{4pt}
\caption{Grounded rate by block and cell, where the grounded rate is the share of scored answers with a successful outcome (Table 11). Block sizes are in the header, a dash marks a block not run in that cell, and defects are counted over all scored answers in the cell. Only Block A describes ordinary use. 95 per cent Wilson intervals for the most common results: 14 of 14, 0.78 to 1.00; 12 of 12, 0.76 to 1.00; 9 of 10, 0.60 to 0.98; 4 of 4, 0.51 to 1.00.}\label{tab:17}
\begin{tabular}{@{}>{\RaggedRight\arraybackslash}p{\dimexpr 0.310\linewidth-2\tabcolsep\relax}>{\RaggedRight\arraybackslash}p{\dimexpr 0.080\linewidth-2\tabcolsep\relax}>{\RaggedRight\arraybackslash}p{\dimexpr 0.080\linewidth-2\tabcolsep\relax}>{\RaggedRight\arraybackslash}p{\dimexpr 0.080\linewidth-2\tabcolsep\relax}>{\RaggedRight\arraybackslash}p{\dimexpr 0.080\linewidth-2\tabcolsep\relax}>{\RaggedRight\arraybackslash}p{\dimexpr 0.080\linewidth-2\tabcolsep\relax}>{\RaggedRight\arraybackslash}p{\dimexpr 0.080\linewidth-2\tabcolsep\relax}>{\RaggedRight\arraybackslash}p{\dimexpr 0.080\linewidth-2\tabcolsep\relax}>{\RaggedRight\arraybackslash}p{\dimexpr 0.130\linewidth-2\tabcolsep\relax}@{}}
\toprule
\textbf{Cell} & \textbf{A (14)} & \textbf{B (12)} & \textbf{C (10)} & \textbf{D (10)} & \textbf{E (6)} & \textbf{F (6)} & \textbf{G (4)} & \textbf{Defects} \\
\midrule
1. Pangu-Weather + Aurora, guards on & 1.000 & 1.000 & 0.900 & 0.900 & 1.000 & 1.000 & 1.000 & 2 of 62 \\
2. Pangu-Weather + Aurora, guards off & 1.000 & 0.917 & 0.900 & 0.900 & 1.000 & 1.000 & 1.000 & 3 of 62 \\
3. Open-Meteo, guards on & 1.000 & 1.000 & 1.000 & 1.000 & - & - & - & 0 of 46 \\
4. FuXi + Aurora, guards on & 1.000 & 1.000 & - & - & - & - & - & 0 of 26 \\
5. Pangu-Weather + Aurora, hierarchical & 0.929 & 0.917 & - & - & - & - & - & 2 of 26 \\
6. Pangu-Weather + Aurora, laptop tier & 0.857 & 0.750 & 0.700 & 0.700 & - & - & - & 11 of 46 \\
\bottomrule
\end{tabular}
\end{table}

On the default configuration every control answer was grounded, and so were those for Open-Meteo and FuXi. Cell 1's two defects were both in adversarial blocks: one unsupported value in a multi-day, multi-domain answer (Block C) and one correct value reported against the wrong field (Block D). No retrieval faults or errors occurred in any cell, so every defect arose when the answer was written.

The comparison with Open-Meteo shows how the capability declaration works. Both cells grounded every Block B answer, but for different reasons. Open-Meteo answered all twelve questions directly, while Pangu-Weather answered seven, several using borrowed rainfall, and correctly stated that the other five fields were unavailable from the selected source. FuXi produced exactly the same split, so the behaviour carries over to a second on-premise model. In this way the orchestration layer closes the gap for rainfall, the field most activity questions depend on, and reports the remaining gaps without filling them in.

The guards did not change grounding measurably. Cells 1 and 2 differ by a single answer: in cell 2, one Block B answer stated a value for a field Pangu-Weather cannot provide. The Absent Field Check detected nothing in cell 1, so the difference is best explained by variation between runs, and no claim is made from a one-answer difference. Cell 5 trails cells 1 and 2 with one unsupported value and one fabricated field, but it differs from them in both orchestrator and guards, since the hierarchical mode implements none, so the two explanations cannot be separated and it is not treated as a guards-off result. Cell 6 is discussed in Section 4.3.

Table 18 gives the mechanism outcomes for cells 1 and 6. In cells 3 and 4 every mechanism ran without a detection or a false positive.

\begin{table}[htbp]
\footnotesize\setlength{\tabcolsep}{4pt}
\caption{Outcomes of the six verification mechanisms in cell 1 (server tier) and cell 6 (laptop tier), both on the default configuration with guards on. `Ran' is the number of turns on which a mechanism executed, `detections' the number of true detections and `false positives' the number of incorrect ones. Tiers are as defined in Table 7.}\label{tab:18}
\begin{tabular}{@{}>{\RaggedRight\arraybackslash}p{\dimexpr 0.187\linewidth-2\tabcolsep\relax}>{\RaggedRight\arraybackslash}p{\dimexpr 0.125\linewidth-2\tabcolsep\relax}>{\RaggedRight\arraybackslash}p{\dimexpr 0.084\linewidth-2\tabcolsep\relax}>{\RaggedRight\arraybackslash}p{\dimexpr 0.136\linewidth-2\tabcolsep\relax}>{\RaggedRight\arraybackslash}p{\dimexpr 0.124\linewidth-2\tabcolsep\relax}>{\RaggedRight\arraybackslash}p{\dimexpr 0.084\linewidth-2\tabcolsep\relax}>{\RaggedRight\arraybackslash}p{\dimexpr 0.136\linewidth-2\tabcolsep\relax}>{\RaggedRight\arraybackslash}p{\dimexpr 0.124\linewidth-2\tabcolsep\relax}@{}}
\toprule
\textbf{Mechanism} & \textbf{Tier} & \textbf{Cell 1 ran} & \textbf{Cell 1 detections} & \textbf{Cell 1 false positives} & \textbf{Cell 6 ran} & \textbf{Cell 6 detections} & \textbf{Cell 6 false positives} \\
\midrule
Date Sanity & Log & 65 & 0 & 0 & 46 & 1 & 2 \\
Data Verifier & Disclose & 52 & 0 & 0 & 46 & 2 & 1 \\
Mirror Validator & Disclose & 26 & 1 & 0 & 20 & 1 & 1 \\
Absent Field Check & Disclose & 52 & 0 & 0 & 46 & 2 & 2 \\
Response Value Fact-Checker & Regenerate & 52 & 1 & 0 & 46 & 4 & 3 \\
Weekday Consistency & Regenerate & 32 & 0 & 0 & 32 & 1 & 1 \\
\bottomrule
\end{tabular}
\end{table}

On the server tier the mechanisms produced no false positives, and the fact-checker's single regeneration succeeded. Because answers are scored as first written, that repair is not reflected in Table 17, so the delivered answer was better than the scored one. On the laptop tier the fact-checker attempted four regenerations, of which three succeeded, and Weekday Consistency repaired its one detection. Counting misses only against the defect class each mechanism targets, the fact-checker missed neither the single unsupported value in cell 1 nor any of the four in cell 6, and the Absent Field Check missed two of the three fabricated fields in cell 6, its other detection being a different kind of defect. The scorer's classes do not record the date and coverage failures the remaining four mechanisms target, so their in-scope misses cannot be counted from these runs.

The Absent Field Check's one correct catch depended on a figure appearing near the field name, and a probe that removed the numerals from the three fabricated-field answers left none detected. A claim made in words, such as ``no rain is expected'', is outside what any numeric check can see. Borrowing rainfall made such claims less frequent by removing the gap that invited them, but did not make them any easier to detect.

The change that did improve the numbers was made at the source. The evaluation found the Response Writer restating Pangu-Weather's humidity-based condition as a rain forecast and, where no rainfall figure existed, stating that no rain was expected and building a recommendation on it. The fix had two stages: the condition was described to the agents by what the heuristic establishes, and the missing field was supplied by borrowing it. Table 19 shows the effect on the default configuration.

\begin{table}[htbp]
\small\setlength{\tabcolsep}{4pt}
\caption{Grounded rate on the default configuration before and after the source-description and capability changes described above, which described Pangu-Weather's derived condition by what it establishes and supplied rainfall by borrowing it from WeatherNext 2. Block sizes are in brackets; Blocks E and F are not shown.}\label{tab:19}
\begin{tabular}{@{}>{\RaggedRight\arraybackslash}p{\dimexpr 0.400\linewidth-2\tabcolsep\relax}>{\RaggedRight\arraybackslash}p{\dimexpr 0.300\linewidth-2\tabcolsep\relax}>{\RaggedRight\arraybackslash}p{\dimexpr 0.300\linewidth-2\tabcolsep\relax}@{}}
\toprule
\textbf{Block} & \textbf{Before} & \textbf{After} \\
\midrule
A (14) & 0.857 & 1.000 \\
B (12) & 1.000 & 1.000 \\
C (10) & 0.600 & 0.900 \\
D (10) & 0.800 & 0.900 \\
G (4) & 0.750 & 1.000 \\
\bottomrule
\end{tabular}
\end{table}

A swing of a few rows could on its own be run-to-run variation, so the stronger evidence is at row level: every recovered answer had failed for the specific reason the fix addresses.

A live failure illustrates how context and checks work together. Asked for the best day next week for an outdoor activity, the system paired a named weekday with a date falling on a different day, although the Router and specialists had resolved and reported the right dates. The Response Writer had no clock and inferred the weekday from context, and every numeric check passed the answer because every number was right. Labelling dates with their weekdays wherever they are emitted, including in the specialists' summaries, which had been dropping them, reduced the error without removing it: on a later run the mispairing reappeared and only the Weekday Consistency check caught it.

A mechanism matched to the failure it was built for can catch that failure, but none of the six can catch a failure outside its design, such as a correct figure attached to the wrong field or a claim made in words, and the changes that improved grounding were made where sources are described and their capabilities declared. Meeting the admissibility criterion therefore does not make a set of checks sufficient. Extending coverage will need a different kind of check, since stricter versions of the existing ones would miss the same failures.

\subsection{Defects found during evaluation}\label{sec:4.7}

Running the evaluation against the live system exposed defects in both the platform and the instruments measuring it. Table 20 lists the main platform defects, all now fixed.

\begin{table}[htbp]
\small\setlength{\tabcolsep}{4pt}
\caption{Main platform defects found during evaluation, the component in which each arose and how it was fixed. All are now fixed. Defects in the evaluation instruments themselves are described in the text.}\label{tab:20}
\begin{tabular}{@{}>{\RaggedRight\arraybackslash}p{\dimexpr 0.420\linewidth-2\tabcolsep\relax}>{\RaggedRight\arraybackslash}p{\dimexpr 0.160\linewidth-2\tabcolsep\relax}>{\RaggedRight\arraybackslash}p{\dimexpr 0.420\linewidth-2\tabcolsep\relax}@{}}
\toprule
\textbf{Defect} & \textbf{Where} & \textbf{Fix} \\
\midrule
Aurora wrote a literal zero where it had no value & Cache writing & Explicit null from extraction to answer, with tests at every stage \\
Aurora's collapsed forecast tail was served as real values & Cache reading & Degeneracy check on every Aurora species \\
CAMS requests rejected for weeks; the server error was retried and misread as an outage & Aurora input & Updated request parameters; single 00:00 or 12:00 UTC base run \\
Pangu-Weather's derived condition restated as a rain forecast, and missing rainfall filled with invented reassurance & Response Writer & Condition described by what it establishes; rainfall borrowed from WeatherNext 2 \\
``Will it rain tomorrow?'' refused under Pangu-Weather although a borrowed figure existed & Query handling & Check based on what the user can obtain, not on what the model predicts \\
Weekday names invented in specialist summaries & Specialists & Weekday labels on every emitted date \\
Coverage limit reported as a capability limit & Horizon handling & Separate messages, read from the cache manifest \\
Absent Field Check judged answers against the requested source & Guard & Judged against the resolved source \\
Backend could not see Slurm jobs; forecast panel did not name its source & Refresh and panels & Host-written job snapshot; source shown on every panel \\
Every welcome-page example would have failed; browsers kept serving an old build & Frontend & Checked examples; no-cache header on the application page \\
\bottomrule
\end{tabular}
\end{table}

The evaluation instruments had defects of their own. Thirteen defects were found in the grounding scorer, and every one of them made the system look better than it was. The most serious was that the guards' own disclosure text was on the scorer's exemption list, so guards-on answers were excused from the fabrication check while guards-off answers were not. This produced an apparent improvement in grounding from 0.60 to 1.00 with the guards on, which would have been this paper's central result and came from one line in the harness. Others included a reference set holding daily values only, so hourly answers were scored at the wrong resolution; true and false metadata stored as 1.0 and 0.0, which could match a stated figure by chance; a forecast of dry weather read as a disclaimer; and a re-scorer that read the live registry, so a capability added after a run would have reclassified that run's fabrications as correct. Audit and pre-flight scripts now test the scorer before each run, and a sanity check tests the results afterwards.

There were also failures in the process around the evaluation. The routing harness failed on every row outside its container while exiting successfully and writing result files; it now refuses to report success if no row was measured. It had also been pointed at a system-owned Ollama instance that listed models but held none of the platform's, so calls hung while the GPU sat idle. Buffered output made a stalled run look the same as a healthy one, an uninstrumented metric was reported as zero, five tests set an environment variable that exists nowhere in the code and so passed while testing nothing, and a hand-maintained project status document had drifted from the generated results. Three earlier figures were withdrawn on audit: the Stage 1 routing accuracy of 92.5 per cent, which had measured a keyword fallback rather than the Router; the Stage 1 grounding rate of 3.3 per cent, which scored the first number in each answer, often a date; and an early server-stage latency comparison of 434.7 against 64.7 seconds with no surviving log and a likely GPU contention confound.

\subsection{Case study: when input availability decides integration}\label{sec:4.8}

FuXi was adopted for one reason: among the models available through the same framework, it was the only one predicting precipitation, which Pangu-Weather does not. Loading it confirmed precipitation in its output, a six-hour step and no new dependencies. The two models were not merged into one source, because splicing one model's temperature onto another's rainfall, from independent runs at different steps, produces a forecast that can contradict itself and matches no published model.

The precipitation then had to be rejected. FuXi takes precipitation as an input as well as producing it, and the initial conditions available to the platform do not include it. Each run therefore started without a precipitation field, and the output collapsed to a near-binary mask, with exactly two distinct values across the whole grid and every step. The values were plausible and would have passed any range check; the problem was found only by comparing cached values for one city against two independent forecasts, which disagreed on days FuXi reported as dry, and the value distribution then made the cause clear. The response was a general degeneracy check: a precipitation field with fewer than a threshold number of distinct wet values is treated as a mask and left absent, and the check stops rejecting automatically once the field contains real values. The same check was later applied to every Aurora species.

This removed the reason FuXi was adopted, and the precipitation gap it left, shared with Pangu-Weather, is now filled by the borrowed fields described in Section 3.4.9. FuXi remains a working second on-premise source with its own humidity forecast. The general finding is that a pretrained model can be installable, loadable and correctly configured and still unusable for the capability it was chosen for, because the initial conditions lack a variable it consumes. Integration feasibility depends on input availability as much as on model capability, which the papers introducing these models do not discuss.

\subsection{Case study: verifying the provenance of a vendor-branded model}\label{sec:4.9}

The provenance protocol was applied to the platform's own on-premise weather source, which had been labelled in the interface, logs and documentation as an NVIDIA Earth-2 model. In fact the source runs Pangu-Weather~\cite{r3} through Earth2Studio, NVIDIA's inference framework. Earth2Studio is NVIDIA's official software, but Pangu-Weather is not among the models NVIDIA markets as Earth-2, so the label overstated whose model it was. The name came from an earlier plan to run FourCastNet 3~\cite{r86}, which NVIDIA does brand as Earth-2, and survived several model changes. Every reference was corrected to name Pangu-Weather and the framework separately.

The obvious follow-up was whether a model NVIDIA does brand as Earth-2 could be run instead. FourCastNet 3 and the spherical Fourier neural operator model both imported cleanly and resolved their checkpoints, which disproved a code comment claiming FourCastNet 3 was unavailable. Neither could be loaded, because both depend on a package NVIDIA distributes only through its own repository, outside the standard package index. An earlier internal account blamed a specific binary incompatibility, but that could not be substantiated for publication, since the container in which it was investigated no longer exists; only the batch log recording the missing package survives, so that is all that is claimed. Likewise, a 60 GB memory requirement recorded in project notes had no primary source and is withdrawn, although independent reports of the model exhausting memory on 48 GB hardware support the same conclusion.

Given this result, the other model claims were checked again: WeatherNext 2's specification against the hosting provider's documentation, and Aurora against Microsoft's official repositories and the exact import statements in the code. Across FourCastNet 3, GraphCast (Section 3.4.7) and FuXi (Section 4.8), what decided suitability was a property of the model's interface, namely dependency availability, native step and input requirements, rather than forecast skill (Table 21). Component labels can be wrong, and where platform branding is applied loosely, a wrong label can pass unnoticed into documentation and from there into publications; checking the labels in this platform took a few hours.

\begin{table}[htbp]
\small\setlength{\tabcolsep}{4pt}
\caption{Candidate on-premise weather models considered for NimbusAI and what decided their suitability. In every case the deciding factor was a property of the model's interface, such as dependency availability, native time step or input requirements, rather than its published forecast skill.}\label{tab:21}
\begin{tabular}{@{}>{\RaggedRight\arraybackslash}p{\dimexpr 0.210\linewidth-2\tabcolsep\relax}>{\RaggedRight\arraybackslash}p{\dimexpr 0.277\linewidth-2\tabcolsep\relax}>{\RaggedRight\arraybackslash}p{\dimexpr 0.233\linewidth-2\tabcolsep\relax}>{\RaggedRight\arraybackslash}p{\dimexpr 0.280\linewidth-2\tabcolsep\relax}@{}}
\toprule
\textbf{Model} & \textbf{Why it was considered} & \textbf{Outcome} & \textbf{Deciding property} \\
\midrule
FourCastNet 3 & Branded by NVIDIA as an Earth-2 model; the original plan for the on-premise source & Imported and resolved its checkpoint but could not be loaded & Depends on a package distributed only through NVIDIA's own repository \\
Spherical Fourier neural operator model & Earth-2 model available in the same framework & Could not be loaded & Same missing package \\
GraphCast & Usually benchmarked slightly ahead of Pangu-Weather & Available with no blocker; not adopted & Six-hour native step against Pangu-Weather's three (Section 3.4.7) \\
FuXi & The only model in the framework predicting precipitation & Integrated; precipitation rejected & Precipitation input missing from the available initial conditions (Section 4.8) \\
Pangu-Weather & Three-hour native step & Adopted as the default weather source & Previously mislabelled as an Earth-2 model; label corrected \\
\bottomrule
\end{tabular}
\end{table}

\subsection{Limitations}\label{sec:4.10}

The first limitation is that Aurora's particulate values rest on an empirical median ratio against independently retrieved values, so they are right in order of magnitude and ranking but not absolutely calibrated, and a calibration against monitoring stations is needed before quantitative air quality claims are made from this source. Aurora also provides no surface gas concentrations from this platform. A conversion from its lowest pressure level (1000 hPa) to surface concentrations was implemented and reverted after it returned zero for every gas and implied an atmospheric density about nineteen times too low, so surface gases are available only when Open-Meteo is selected.

Derived and borrowed fields also have limits: condition codes and cloud cover for Pangu-Weather and FuXi are estimates. Their rainfall is WeatherNext 2's forecast, so nothing here says anything about either model's own precipitation skill. WeatherNext 2 is served as the mean of 64 members, which flattens rainfall peaks: a day on which half the members give 5 mm and half give none averages to 2.5 mm, which is more skilful on average but understates the risk on the wet day itself. Hourly values from Class C sources are interpolations.

The verification mechanisms all compare numbers, so they cannot detect a claim made in words, and the hierarchical mode implements none of them.

All of the blocks are small, so a rate of 1.000 on 14 answers has a lower 95 per cent bound near 0.78, one answer moves Block G by 0.25, and no conclusion here rests on a difference of one or two answers. Cells 3, 4 and 5 ran only some of the blocks, so the evidence is uneven across cells. Each grounding cell was run once, so run-to-run variance cannot be separated from differences between cells, and the language models are non-deterministic.

The classification of answers is automated by a rule-based scorer, and the thirteen defects found in it all favoured the system, which suggests others may remain. Every result file keeps the full answer text so classifications can be corrected without rerunning the queries, but no human check of the classifications is reported.

Coverage was also narrow, since most queries used one location, one week of weather and a UK grid. Blocks B to G are adversarial by construction and do not describe real traffic, so only Block A speaks to ordinary use.

Finally, some deployment constraints remain. With a single accelerator, cache refreshes and interactive serving cannot run at the same time. Feedback is recorded but drives no adaptation, and the single-user deployment cannot measure agreement between raters. Nimbus Brain is unmaintained, and the hierarchical mode was evaluated for grounding on Blocks A and B only.

\section{Conclusions and Future Work}\label{sec:5}

This work presented NimbusAI, to the authors' knowledge the first multi-agent AI system for the atmospheric sciences that couples open-weight language models, from SLMs to LLMs, with several open-weight AI weather and air quality forecasting models running on the operator's own infrastructure, and makes state-of-the-art data-driven forecasting available through natural language. Based on the methodology and results, the following conclusions can be drawn:

\begin{itemize}
  \item A declarative source registry makes heterogeneous forecasting technologies interchangeable. Six sources spanning conventional NWP (Open-Meteo), hosted AI emulators (WeatherNext 2 and AIFS) and on-premise AI models (Pangu-Weather, FuXi and Aurora) share one dispatch interface and data contract, and a model reachable over HTTP can be added by configuration alone.
  \item Compute-intensive AI forecasting models can serve a conversational system through a batch cache. Separating scheduled whole-region inference from a read-only interpolating reader makes models with hour-long inference usable in real time, keeps accelerator dependencies out of the web service, and lets the platform refresh its caches on launch and show users how much forecast coverage remains.
  \item Integration cost was dominated by reconciliation and input availability rather than by running the models. Units, time frames, calendar alignment, normalisation and input request formats caused most integration defects, several of them silent, and a model chosen for its precipitation could not deliver it because the initial conditions lacked that variable.
  \item Declaring every field as predicted, derived, borrowed or absent lets sparse model output answer users' questions without fabrication. On the default configuration every control answer was grounded, as it was with Open-Meteo and FuXi, the on-premise sources answered questions about unavailable fields by stating the gap, and borrowing a single field family, rainfall, closed the gap that most affected activity questions.
  \item Much of the deterministic scaffolding in agentic pipelines substitutes for language model capacity. Mechanisms acting before the agent were removable with the server-tier LLMs but not with the laptop-tier SLMs, and with only the models changed, specialist selection fell from 0.972 to 0.722 exact match and control-block grounding from 1.000 to 0.857.
  \item Post-hoc verification that meets the admissibility criterion is not sufficient on its own. Runs with and without it differed by a single answer, the changes that improved grounding were made to source descriptions and capabilities, and a numeric check cannot see a claim made in words.
  \item Sequential orchestration suits this domain best. It selected specialists with perfect recall and an F1 score of 0.987, whereas hierarchical delegation was about as accurate but 4.3 times slower at the median, with 7 of 36 queries over 300 seconds, and the unmaintained bespoke pipeline was fastest but least accurate.
  \item The most skilful model is not always the one that answers best. Native time step, the breadth of output fields and whether a model runs on the available hardware decided answer quality here, and three candidate models were constrained or rejected on interface properties rather than skill.
  \item Evaluation instruments need the same scrutiny as the system. Thirteen scorer defects, all favourable to the system, and three withdrawn earlier figures show that a published number needs a tested harness and a retained artefact behind it.
\end{itemize}

Several directions for future work follow from these results:

\begin{itemize}
  \item The clearest technical need is a grounding check that is not numeric, testing each claim in an answer against the retrieved record so that statements made in words can be verified.
  \item The evaluation should be strengthened with a human check of the automated classifications, repeated grounding runs to measure run-to-run variance, full block coverage for every cell, and locations and weather beyond one UK week.
  \item The guards should be ported to the hierarchical mode, and its slow cases broken down step by step.
  \item The 64-member WeatherNext 2 ensemble is retrieved but not yet shown, and communicating forecast uncertainty in plain language is probably the most useful capability the platform has but does not yet expose.
  \item An observational calibration would put Aurora on the same footing as the weather sources, and composing capabilities across models more generally is a question the registry can now support.
  \item On the user side, the web application should be made fully compatible with mobile devices, and a speech-to-text feature should let users ask their questions aloud, which would also help users with accessibility needs and those asking questions while outdoors.
\end{itemize}

More broadly, this work suggests that the delivery layer for atmospheric AI deserves study in its own right. The models are increasingly open and the hardware to run them is increasingly available, but little published work addresses the architecture that connects them to the people whose decisions they should inform, with provenance preserved, missing values reported as missing and the limits of verification measured. The details of NimbusAI are specific to the atmospheric sciences, although the same design choices could apply in other domains where language models deliver the output of scientific models.

\section*{Authorship Statement}

Bayley Knights: Conceptualization, Methodology, Software, Investigation, Validation, Formal analysis, Data curation, Visualization, Writing -- original draft. Erick Giovani Sperandio Nascimento: Conceptualization, Methodology, Supervision, Resources, Project administration, Writing -- review and editing.

\section*{Declaration of Competing Interest}

The authors declare that they have no known competing financial interests or personal relationships that could have appeared to influence the work reported in this paper.

\section*{Declaration of Generative AI and AI-Assisted Technologies in the Writing Process}

During the preparation of this work the authors used Claude (Anthropic) to assist with editing the text and with producing figures. After using this tool, the authors reviewed and edited the content as needed and take full responsibility for the content of the publication.

\section*{Code Availability}

The source code, container definitions, evaluation harnesses and result files are kept in a private repository and are not publicly released at present. They are available from the corresponding author on reasonable request and will be made available to editors and reviewers during peer review.

\section*{Acknowledgements}

The authors express their appreciation to the Surrey Institute for People-Centred Artificial Intelligence at the University of Surrey for access to the compute infrastructure on which the on-premise models were run. The authors also thank the National Council for Scientific and Technological Development (CNPq, Brazil) for its support, as Erick G. Sperandio Nascimento is a CNPq technological development fellow (Proc. 313527/2026-1). 

The work depends on openly released models, data and software, and the authors acknowledge their providers: the Pangu-Weather, FuXi and Aurora teams for releasing model weights; the European Centre for Medium-Range Weather Forecasts for ERA5, the Copernicus Atmosphere Monitoring Service analyses and AIFS; the US National Oceanic and Atmospheric Administration for the GFS analysis; Google DeepMind for WeatherNext 2; Open-Meteo and OpenAQ for their freely available data; and the maintainers of NVIDIA Earth2Studio, CrewAI, Django, React, Ollama, Docker, Apptainer and Slurm.

\clearpage
\appendix
\section{Web application}\label{app:A}
\setcounter{figure}{0}\renewcommand{\thefigure}{A\arabic{figure}}

This appendix describes the interface through which the oversight features of Section 3.7 are exposed. Most of it dates from Stage 1: a streamed conversation, reorderable location cards with geocoded search, hourly and multi-day forecast panels beside the conversation, inline charts, saved and temporary chats, Plans that set a default location and standing instructions, eight themes and a basic mobile layout. Location search is restricted to the United Kingdom, matching the grid over which the Class C caches are computed, and the restriction is enforced on the server.

In Stage 4 the settings panel was reorganised. Its General section, covering theme, layout and display options, was restored after being lost in an earlier change, and it has separate sections for the orchestration mode, the Guards toggle, the weather and air quality sources and the per-role models. Each mode, guard and source has a short description with a ``show more'' option giving fuller detail, and the source descriptions are generated from the registry, so they state what each model predicts, derives, borrows and lacks. On-premise sources show the coverage bar described in Section 3.4.6. The source descriptions given to the agents were rewritten at the same time: Pangu-Weather's derived condition is now described by what the heuristic establishes, such as humid with heavy cloud. Previously it was given a weather label that the Response Writer had been restating as a rain forecast.

Charts are chosen by a rule-based planner working from the Router's intent and the retrieved fields, which replaced a model-driven planner in Stage 1 because it chose inconsistently. The planner drops any chart whose data was not retrieved, and when charts are switched off the server no longer plans or fetches them. The welcome page offers example questions, all of which were checked to run successfully against the deployed system, since an earlier set would all have failed. Figures A1 to A5 show the main views.

\begin{figure}[H]
\centering
\includegraphics[width=1.00\linewidth]{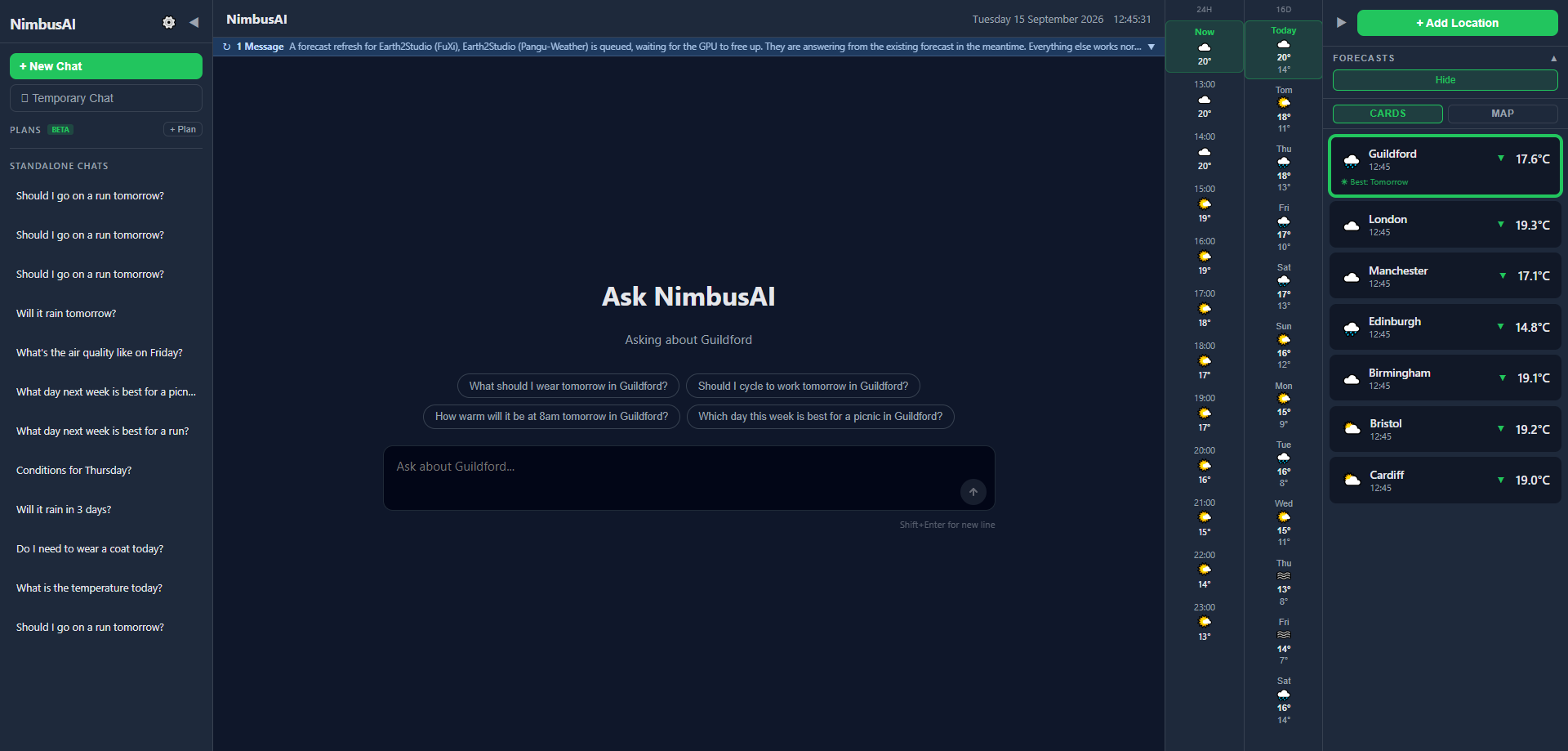}
\caption{The NimbusAI interface on first load. The conversation panel sits beside location cards and hourly and multi-day forecast strips, the welcome page offers example questions that were checked against the deployed system, and a refresh banner appears below the top bar while an on-premise cache refresh is running.}\label{fig:A1}
\end{figure}

\begin{figure}[H]
\centering
\includegraphics[width=0.43\linewidth]{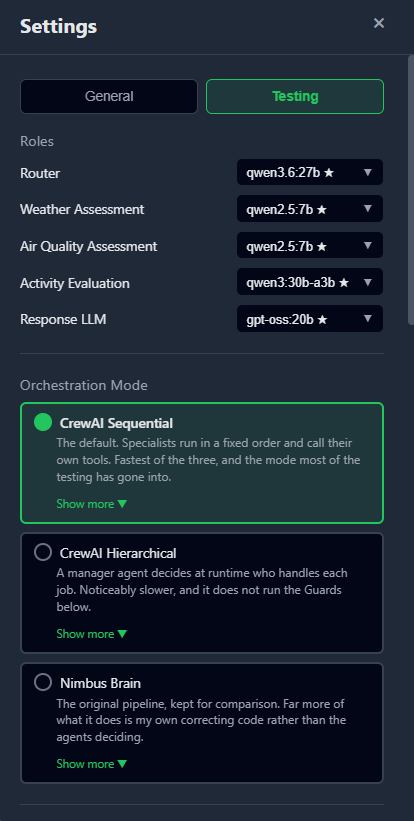}
\caption{The settings panel, showing the orchestration mode selector and the per-role language model selectors through which an operator can change how answers are produced at runtime, without a restart.}\label{fig:A2}
\end{figure}

\begin{figure}[H]
\centering
\includegraphics[width=0.45\linewidth]{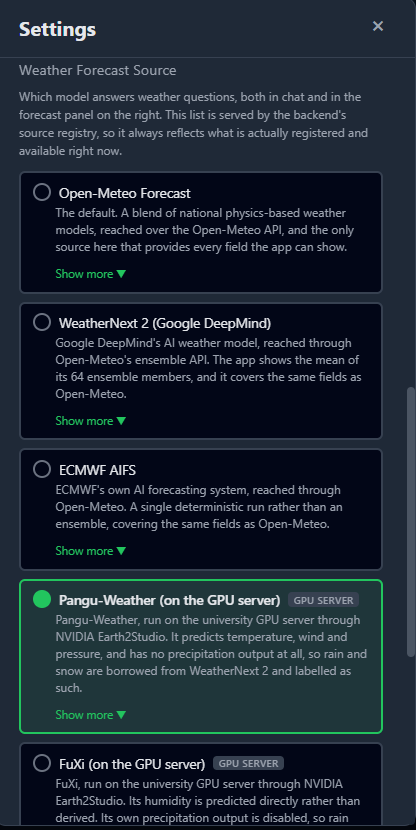}\hfill
\includegraphics[width=0.45\linewidth]{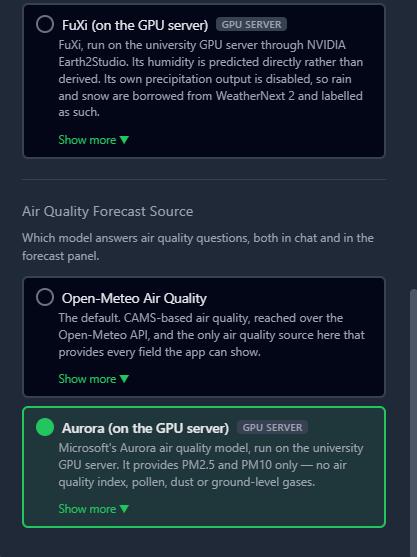}\hfill
\caption{The weather and air quality source selectors. Descriptions are generated from the source registry and state what each model predicts, derives, borrows and lacks, and on-premise sources show a bar giving the forecast days left in their cache.}\label{fig:A3}
\end{figure}

\begin{figure}[H]
\centering
\includegraphics[width=0.93\linewidth]{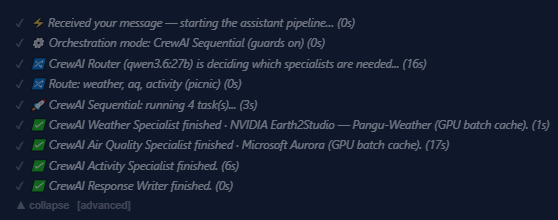}
\caption{The expanded per-message log for a multi-domain query, showing the Router's decision and each specialist together with the source that served its data.}\label{fig:A4}
\end{figure}

\begin{figure}[H]
\centering
\includegraphics[width=0.92\linewidth]{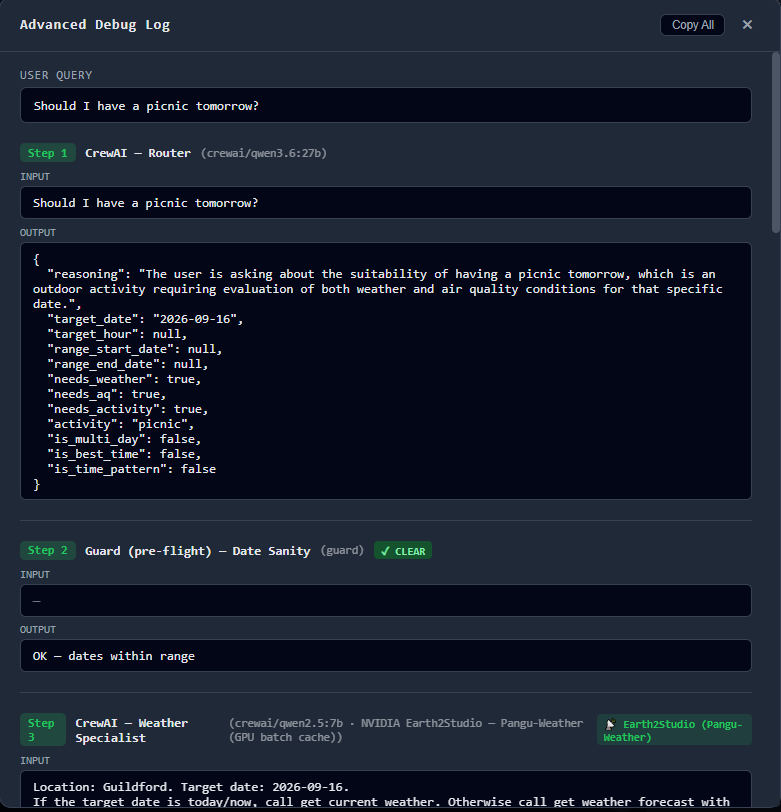}
\caption{The advanced log for the same query as Figure A4, giving the full step-by-step record that is stored with the message and can be exported.}\label{fig:A5}
\end{figure}

\section{Example interactions}\label{app:B}
\setcounter{figure}{0}\renewcommand{\thefigure}{B\arabic{figure}}

The interactions below exercise the platform end to end on the default configuration (CrewAI Sequential with Pangu-Weather and Aurora). They are included because the decomposition, source attribution and verification outcomes are visible in the interface as well as in the code (Figures B1 to B5).

\begin{figure}[H]
\centering
\includegraphics[width=0.90\linewidth]{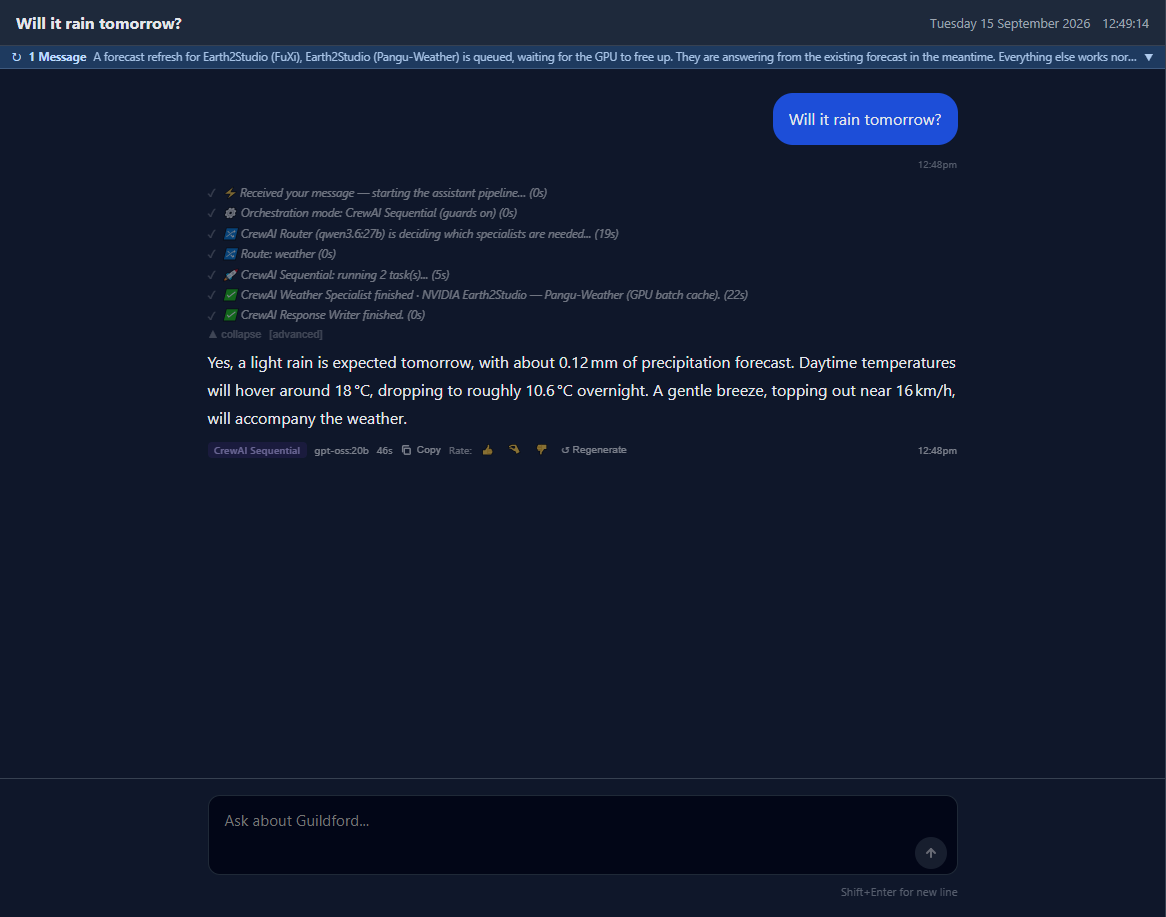}
\caption{Single-domain retrieval for ``Will it rain tomorrow?''. The Router calls only the weather specialist, so neither the air quality nor the activity specialist runs.}\label{fig:B1}
\end{figure}

\begin{figure}[H]
\centering
\includegraphics[width=1.00\linewidth]{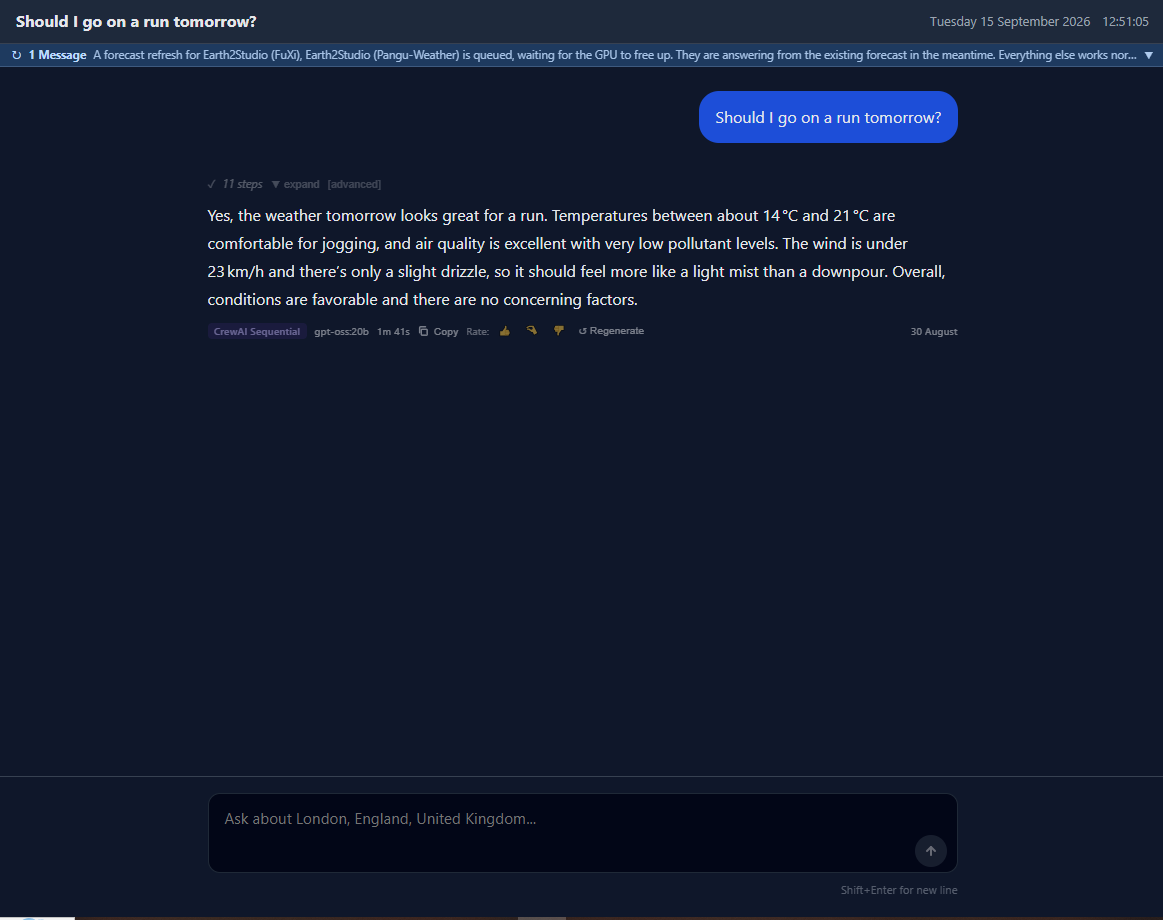}
\caption{Multi-domain reasoning with an activity judgement for ``Should I go on a run tomorrow?''. The weather and air quality specialists both run, and the activity specialist combines their findings into a recommendation.}\label{fig:B2}
\end{figure}

\begin{figure}[H]
\centering
\includegraphics[width=0.84\linewidth]{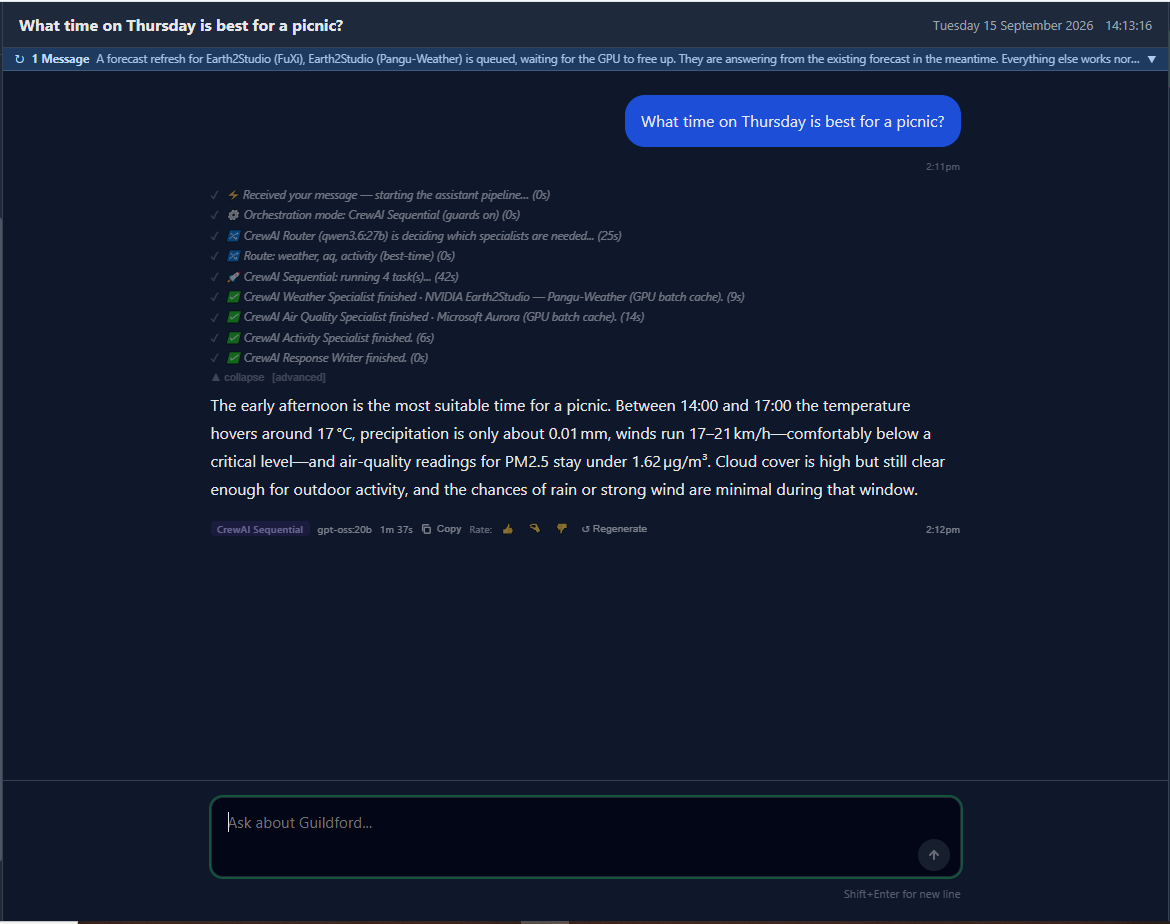}
\caption{Temporal search within a named day for ``What time on Thursday is best for a picnic?''. Hourly values are interpolated from Pangu-Weather's three-hourly step (Section 3.4.7).}\label{fig:B3}
\end{figure}

\begin{figure}[H]
\centering
\includegraphics[width=0.84\linewidth]{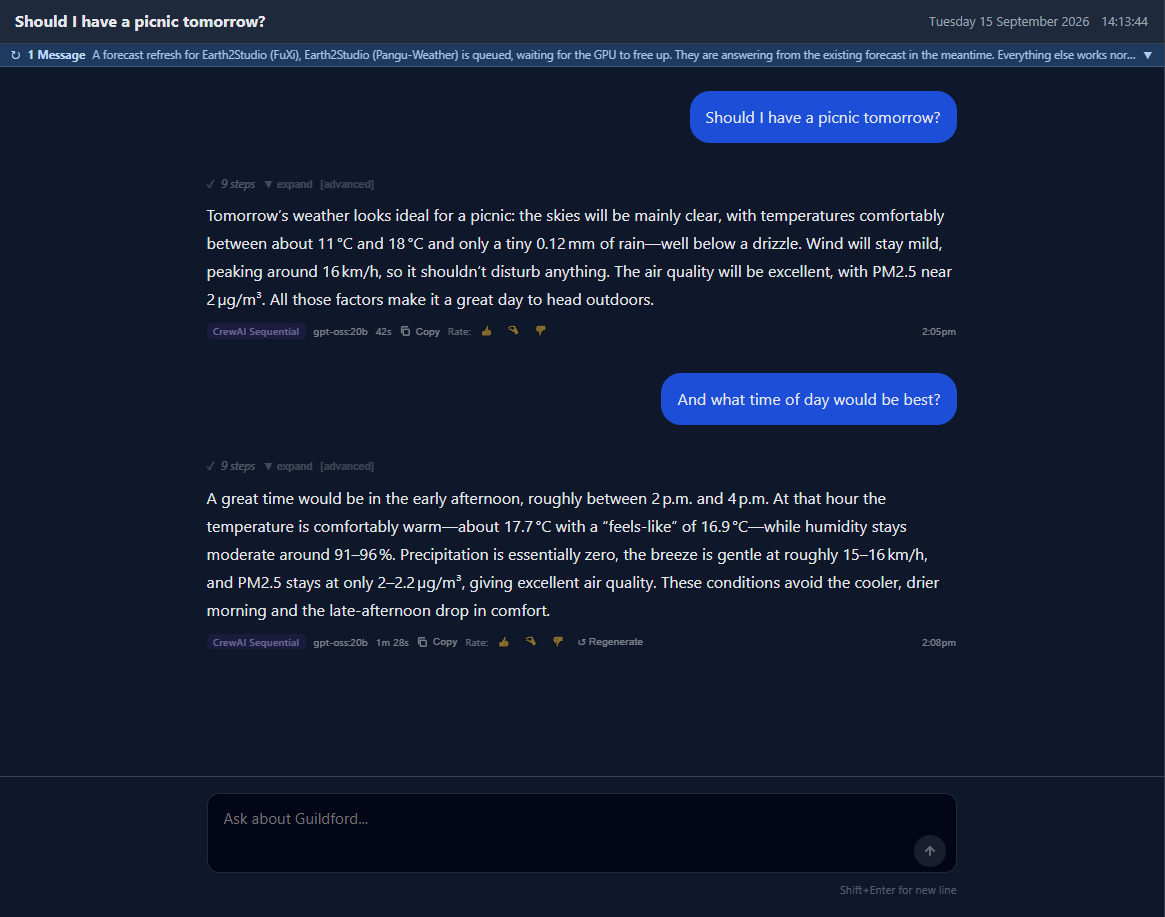}
\caption{Conversational memory across two turns: ``Should I have a picnic tomorrow in Guildford?'' followed by ``And what time of day would be best?''. The second answer reuses the location and date from the first turn.}\label{fig:B4}
\end{figure}

\begin{figure}[H]
\centering
\includegraphics[width=0.91\linewidth]{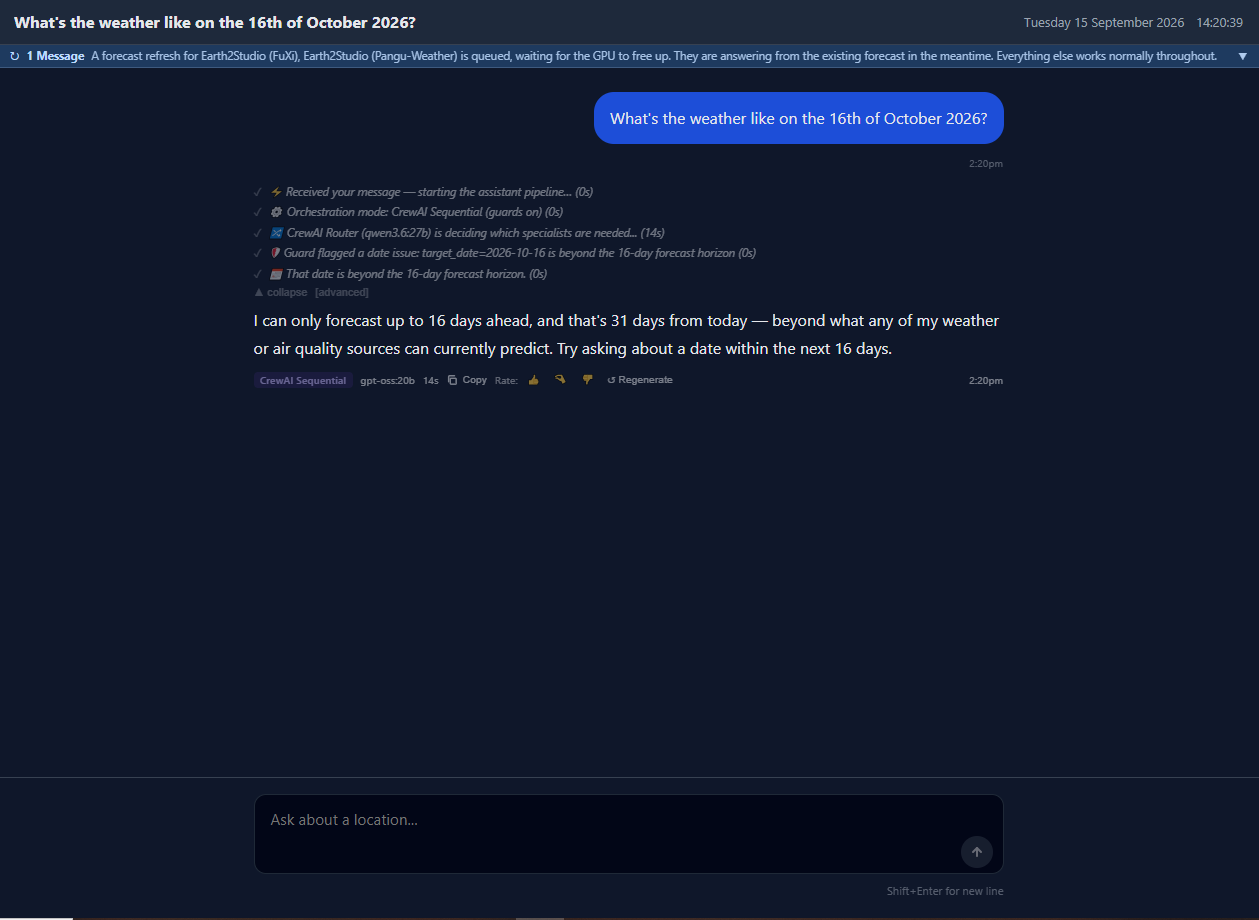}
\caption{A scope boundary. For a query beyond the sixteen-day horizon, the always-on boundary check explains the limit instead of returning an empty answer.}\label{fig:B5}
\end{figure}


\begin{thebibliography}{99}
\bibitem{r1} Kitagawa, Y. K. L., Kumar, P., Galvão, E. S., Santos, J. M., Reis, N. C., Moreira, D. M. and Sperandio Nascimento, E. G. ``Exposure and dose assessment of school children to air pollutants in a tropical coastal-urban area.'' \emph{Science of the Total Environment}, 149747, 2021.
\bibitem{r2} Kumar, P. et al.~``Urban greening for climate resilient and sustainable cities: grand challenges and opportunities.'' \emph{Frontiers in Sustainable Cities}, vol.~7, 1595280, 2025.
\bibitem{r3} Bi, K., Xie, L., Zhang, H., Chen, X., Gu, X. and Tian, Q. ``Accurate medium-range global weather forecasting with 3D neural networks.'' \emph{Nature}, vol.~619, no. 7970, pp.~533--538, 2023. DOI: 10.1038/s41586-023-06185-3
\bibitem{r4} Lam, R., Sanchez-Gonzalez, A., Willson, M. et al.~``Learning skillful medium-range global weather forecasting.'' \emph{Science}, vol.~382, no. 6677, pp.~1416--1421, 2023. DOI: 10.1126/science.adi2336
\bibitem{r5} Pathak, J., Subramanian, S., Harrington, P. et al.~``FourCastNet: a global data-driven high-resolution weather model using adaptive Fourier neural operators.'' arXiv:2202.11214, 2022. DOI: 10.48550/arXiv.2202.11214
\bibitem{r6} Bonev, B., Kurth, T., Hundt, C. et al.~``Spherical Fourier neural operators: learning stable dynamics on the sphere.'' In \emph{Proceedings of the 40th International Conference on Machine Learning (ICML)}, PMLR 202, pp.~2806--2823, 2023.
\bibitem{r7} Chen, L., Zhong, X., Zhang, F., Cheng, Y., Xu, Y., Qi, Y. and Li, H. ``FuXi: a cascade machine learning forecasting system for 15-day global weather forecast.'' \emph{npj Climate and Atmospheric Science}, vol.~6, 190, 2023. DOI: 10.1038/s41612-023-00512-1
\bibitem{r8} Lang, S., Alexe, M., Chantry, M. et al.~``AIFS: ECMWF's data-driven forecasting system.'' arXiv:2406.01465, 2024. DOI: 10.48550/arXiv.2406.01465. AIFS Single entered operational status at ECMWF in February 2025.
\bibitem{r9} Price, I., Sanchez-Gonzalez, A., Alet, F. et al.~``Probabilistic weather forecasting with machine learning.'' \emph{Nature}, vol.~637, no. 8044, pp.~84--90, 2025. DOI: 10.1038/s41586-024-08252-9
\bibitem{r10} Alet, F., Price, I., El-Kadi, A. et al.~``Skillful joint probabilistic weather forecasting from marginals.'' arXiv:2506.10772, 2025. DOI: 10.48550/arXiv.2506.10772. This describes the Functional Generative Network underlying WeatherNext 2, which supersedes the diffusion-based GenCast model of [9].
\bibitem{r11} Bodnar, C., Bruinsma, W. P., Lucic, A. et al.~``A foundation model for the Earth system.'' \emph{Nature}, vol.~641, no. 8065, pp.~1180--1187, 2025. DOI: 10.1038/s41586-025-09005-y
\bibitem{r12} Hersbach, H. et al.~``The ERA5 global reanalysis.'' \emph{Quarterly Journal of the Royal Meteorological Society}, vol.~146, no. 730, pp.~1999--2049, 2020.
\bibitem{r13} Copernicus Atmosphere Monitoring Service. ``Global atmospheric composition data.'' ECMWF. Available at: \url{https://atmosphere.copernicus.eu/} (accessed 19 October 2026).
\bibitem{r14} Yao, S. et al.~``ReAct: synergizing reasoning and acting in language models.'' \emph{ICLR}, 2023.
\bibitem{r15} Shinn, N. et al.~``Reflexion: language agents with verbal reinforcement learning.'' \emph{NeurIPS}, 2023.
\bibitem{r16} Wang, J. et al.~``Mixture-of-Agents enhances large language model capabilities.'' arXiv:2406.04692, 2024.
\bibitem{r17} Ji, Z. et al.~``Survey of hallucination in natural language generation.'' \emph{ACM Computing Surveys}, vol.~55, no. 12, pp.~1--38, 2023.
\bibitem{r18} Vaghefi, S. A. et al.~``ChatClimate: grounding conversational AI in climate science.'' \emph{Communications Earth and Environment}, 2023.
\bibitem{r19} Acharya, V., Pisharodi, A., Mondal, R., Rafiuddin, M. and Batra, N. ``VayuChat: an LLM-powered conversational interface for air quality data analytics.'' In \emph{Proceedings of the ACM IKDD Conference on Data Science (CODS)}, 2025. arXiv:2511.01046.
\bibitem{r20} Varambally, S., Fisher, M., Thakker, J. et al. ``Zephyrus: an agentic framework for weather science.'' In \emph{International Conference on Learning Representations (ICLR)}, 2026. arXiv:2510.04017.
\bibitem{r21} Sukhorukov, D., Zakharov, A., Glazkov, N. et al. ``A modular LLM-agent system for transparent multi-parameter weather interpretation.'' arXiv:2512.11819, 2025.
\bibitem{r22} Russell, S. and Norvig, P. \emph{Artificial Intelligence: A Modern Approach}, 4th ed.~Pearson, 2020.
\bibitem{r23} Wooldridge, M. \emph{An Introduction to MultiAgent Systems}, 2nd ed.~Wiley, 2009.
\bibitem{r24} Rao, A. S. and Georgeff, M. P. ``BDI agents: from theory to practice.'' \emph{ICMAS}, 1995.
\bibitem{r25} Brooks, R. A. ``A robust layered control system for a mobile robot.'' \emph{IEEE Journal of Robotics and Automation}, vol.~2, no. 1, pp.~14--23, 1986.
\bibitem{r26} Vaswani, A. et al.~``Attention is all you need.'' \emph{NeurIPS}, vol.~30, 2017.
\bibitem{r27} OpenAI. ``GPT-4 technical report.'' arXiv:2303.08774, 2023.
\bibitem{r28} Anthropic. ``The Claude 3 model family.'' 2024. Available at: \url{https://www.anthropic.com/news/claude-3-family} (accessed 19 October 2026).
\bibitem{r29} Grattafiori, A. et al.~``The Llama 3 herd of models.'' arXiv:2407.21783, 2024.
\bibitem{r30} Qwen Team, Alibaba Cloud. ``Qwen2.5 technical report.'' arXiv:2412.15115, 2024.
\bibitem{r31} Oliveira, R. S. de and Sperandio Nascimento, E. G. ``Transformer-based large language foundation models for text generation: a comprehensive literature review for different languages and application domains.'' \emph{Information Processing and Management}, vol.~63, no. 2, 104477, 2026.
\bibitem{r32} LangChain, Inc.~``LangChain documentation.'' 2024--2026. Available at: \url{https://docs.langchain.com/} (accessed 19 October 2026).
\bibitem{r33} Moura, J. ``CrewAI: framework for orchestrating role-playing autonomous AI agents.'' 2024--2026. Available at: \url{https://docs.crewai.com/} (accessed 19 October 2026).
\bibitem{r34} Wang, L. et al.~``Plan-and-Solve prompting: improving zero-shot chain-of-thought reasoning by large language models.'' \emph{ACL}, 2023.
\bibitem{r35} Schick, T. et al.~``Toolformer: language models can teach themselves to use tools.'' \emph{NeurIPS}, 2023.
\bibitem{r36} Chroma. ``ChromaDB: the AI-native open-source embedding database.'' 2024--2026. Available at: \url{https://docs.trychroma.com/} (accessed 19 October 2026).
\bibitem{r37} Lewis, P. et al.~``Retrieval-augmented generation for knowledge-intensive NLP tasks.'' \emph{NeurIPS}, vol.~33, 2020.
\bibitem{r38} Wu, Q. et al.~``AutoGen: enabling next-gen LLM applications via multi-agent conversation.'' arXiv:2308.08155, 2023.
\bibitem{r39} Anthropic. ``Model Context Protocol specification.'' 2024--2026. Available at: \url{https://modelcontextprotocol.io/specification} (accessed 19 October 2026).
\bibitem{r40} Guedes Filho, D. F., Moret, M. A. and Sperandio Nascimento, E. G. ``A custom reinforcement learning environment for hybrid renewable energy systems: design and implementation.'' \emph{IEEE Access}, 2025.
\bibitem{r41} Souza, N. B. P., Sperandio Nascimento, E. G. and Moreira, D. M. ``Performance evaluation of the WRF model in a tropical region: wind speed analysis at different sites.'' \emph{Atmósfera}, vol.~36, no. 2, pp.~253--277, 2023.
\bibitem{r42} Kitagawa, Y. K. L., Albuquerque, T. T. A., Kumar, P., Moreira, D. M. and Sperandio Nascimento, E. G. ``Coastal-urban meteorology: a sensitivity study using the WRF-urban model.'' \emph{Urban Climate}, vol.~44, 101185, 2022.
\bibitem{r43} Box, G. E. P., Jenkins, G. M., Reinsel, G. C. and Ljung, G. M. \emph{Time Series Analysis: Forecasting and Control}, 5th ed.~Wiley, 2015.
\bibitem{r44} Taylor, S. J. and Letham, B. ``Forecasting at scale.'' \emph{The American Statistician}, vol.~72, no. 1, pp.~37--45, 2018.
\bibitem{r45} Chen, T. and Guestrin, C. ``XGBoost: a scalable tree boosting system.'' \emph{KDD}, 2016, pp.~785--794.
\bibitem{r46} Ke, G. et al.~``LightGBM: a highly efficient gradient boosting decision tree.'' \emph{NeurIPS}, vol.~30, 2017.
\bibitem{r47} Breiman, L. ``Random Forests.'' \emph{Machine Learning}, vol.~45, no. 1, pp.~5--32, 2001.
\bibitem{r48} Galvão, S. L. J., Ortiz, J. C. M., Kitagawa, Y. K. L., Conterato, F. S., Moreira, D. M., Kumar, P. and Sperandio Nascimento, E. G. ``Particulate matter forecasting using different deep neural network topologies and wavelets for feature augmentation.'' \emph{Atmosphere}, vol.~13, no. 9, 1451, 2022.
\bibitem{r49} Araujo, M. L. S., Kitagawa, Y. K. L., Moreira, D. M. and Sperandio Nascimento, E. G. ``Forecasting tropospheric ozone using neural networks and wavelets: case study of a tropical coastal-urban area.'' In \emph{Computational Intelligence Methodologies Applied to Sustainable Development Goals}, Springer, 2022, pp.~159--173.
\bibitem{r50} Sperandio Nascimento, E. G., de Melo, T. A. C. and Moreira, D. M. ``A transformer-based deep neural network with wavelet transform for forecasting wind speed and wind energy.'' \emph{Energy}, vol.~278, 127678, 2023.
\bibitem{r51} Pagano, T. P. et al.~``Bias and unfairness in machine learning models: a systematic review on datasets, tools, fairness metrics, and identification and mitigation methods.'' \emph{Big Data and Cognitive Computing}, vol.~7, no. 1, 15, 2023.
\bibitem{r52} Loureiro, R. B. et al.~``Correlation-based methods for representative fairness metric selection: an empirical study on efficiency and caveats in model evaluation.'' \emph{Expert Systems with Applications}, vol.~268, 126344, 2025.
\bibitem{r53} Met Office. ``Met Office weather application.'' 2026. Available at: \url{https://apps.apple.com/app/id1068146838} (accessed 19 October 2026).
\bibitem{r54} Apple Inc.~``Apple Weather.'' 2026. Available at: \url{https://apps.apple.com/app/weather/id1069513131} (accessed 19 October 2026).
\bibitem{r55} The Weather Company. ``Weather.com.'' 2026. Available at: \url{https://weather.com/} (accessed 19 October 2026).
\bibitem{r56} AccuWeather Inc.~``AccuWeather.'' 2026. Available at: \url{https://www.accuweather.com/} (accessed 19 October 2026).
\bibitem{r57} Windy.com. ``Windy.'' 2026. Available at: \url{https://www.windy.com/} (accessed 19 October 2026).
\bibitem{r58} IQAir. ``IQAir air quality platform.'' 2026. Available at: \url{https://www.iqair.com/} (accessed 19 October 2026).
\bibitem{r59} Department for Environment, Food and Rural Affairs. ``UK-AIR: air information resource.'' 2026. Available at: \url{https://uk-air.defra.gov.uk/} (accessed 19 October 2026).
\bibitem{r60} Copernicus Climate Change Service. ``Climate Data Store.'' ECMWF, 2026. Available at: \url{https://cds.climate.copernicus.eu/} (accessed 19 October 2026).
\bibitem{r61} Koldunov, N. and Jung, T. ``Local climate services for all, courtesy of large language models.'' \emph{Communications Earth and Environment}, vol. 5, 13, 2024. DOI: 10.1038/s43247-023-01199-1
\bibitem{r62} Song, J., Ma, C. and Ran, M. ``AirGPT: pioneering the convergence of conversational AI with atmospheric science.'' \emph{npj Climate and Atmospheric Science}, vol. 8, 179, 2025. DOI: 10.1038/s41612-025-01070-4
\bibitem{r63} Rasp, S., Hoyer, S., Merose, A. et al. ``WeatherBench 2: a benchmark for the next generation of data-driven global weather models.'' \emph{Journal of Advances in Modeling Earth Systems}, vol. 16, e2023MS004019, 2024. DOI: 10.1029/2023MS004019
\bibitem{r64} Wang, H. et al. ``ClimAgent: LLM as agents for autonomous open-ended climate science analysis.'' arXiv:2604.16922, 2026.
\bibitem{r65} Sukhorukov, D., Zakharov, A., Glazkov, N. et al. ``Hierarchical AI-Meteorologist: LLM-agent system for multi-scale and explainable weather forecast reporting.'' arXiv:2511.23387, 2025.
\bibitem{r66} Nguyen, T. et al.~``ClimaX: a foundation model for weather and climate.'' \emph{ICML}, 2023.
\bibitem{r67} Open-Meteo. ``Open-Meteo free weather API.'' 2024--2026. Available at: \url{https://open-meteo.com/} (accessed 19 October 2026).
\bibitem{r68} Ollama. ``Ollama: run large language models locally.'' 2024--2026. Available at: \url{https://ollama.com/} (accessed 19 October 2026).
\bibitem{r69} Groq, Inc.~``GroqCloud API documentation.'' 2024--2026. Available at: \url{https://console.groq.com/docs} (accessed 19 October 2026).
\bibitem{r70} OpenAQ. ``OpenAQ open air quality data platform.'' 2024--2026. Available at: \url{https://openaq.org/} (accessed 19 October 2026).
\bibitem{r71} Yoo, A. B., Jette, M. A. and Grondona, M. ``SLURM: Simple Linux Utility for Resource Management.'' In \emph{Job Scheduling Strategies for Parallel Processing}, Springer, 2003, pp.~44--60.
\bibitem{r72} Apptainer. ``Apptainer container platform documentation.'' Linux Foundation, 2024--2026. Available at: \url{https://apptainer.org/docs/} (accessed 19 October 2026).
\bibitem{r73} Knights, B. ``A novel AI agentic-based platform for atmospheric sciences.'' Final Year Project Report, School of Computer Science and Electronic Engineering, University of Surrey, 2026.
\bibitem{r74} Meta Platforms, Inc.~``React documentation.'' 2024--2026. Available at: \url{https://react.dev/} (accessed 19 October 2026).
\bibitem{r75} Django Software Foundation. ``Django documentation.'' 2024--2026. Available at: \url{https://docs.djangoproject.com/} (accessed 19 October 2026).
\bibitem{r76} Docker, Inc.~``Docker documentation.'' 2024--2026. Available at: \url{https://docs.docker.com/} (accessed 19 October 2026).
\bibitem{r77} F5, Inc. ``nginx documentation.'' 2024--2026. Available at: \url{https://nginx.org/en/docs/} (accessed 19 October 2026).
\bibitem{r78} Robinson, N. and the NVIDIA Earth-2 team. ``Earth2Studio: an open inference toolkit for AI weather forecasting.'' EGU General Assembly 2026, Vienna, EGU26-21905, 2026. DOI: 10.5194/egusphere-egu26-21905. Software documentation at \url{https://nvidia.github.io/earth2studio/} (accessed 19 October 2026).
\bibitem{r79} National Centers for Environmental Prediction, NOAA. ``Global Forecast System (GFS).'' 2026. Available at: \url{https://www.ncei.noaa.gov/products/weather-climate-models/global-forecast} (accessed 19 October 2026).
\bibitem{r80} Yang, A. et al.~``Qwen3 technical report.'' arXiv:2505.09388, 2025.
\bibitem{r81} Microsoft. ``Phi-4-mini technical report: compact yet powerful multimodal language models via mixture-of-LoRAs.'' arXiv:2503.01743, 2025. 
\bibitem{r82} Jiang, A. Q. et al.~``Mistral 7B.'' arXiv:2310.06825, 2023.
\bibitem{r83} OpenAI. ``gpt-oss-120b and gpt-oss-20b model card.'' arXiv:2508.10925, 2025. 
\bibitem{r84} Gemma Team. ``Gemma 2: improving open language models at a practical size.'' arXiv:2408.00118, 2024.
\bibitem{r85} Wilson, E. B. ``Probable inference, the law of succession, and statistical inference.'' \emph{Journal of the American Statistical Association}, vol. 22, no. 158, pp. 209--212, 1927.
\bibitem{r86} Bonev, B., Kurth, T., Mahesh, A. et al. ``FourCastNet 3: a geometric approach to probabilistic machine-learning weather forecasting at scale.'' arXiv:2507.12144, 2025.
\end{thebibliography}
\end{document}